\documentclass{article}
\usepackage{ijcai27}
\usepackage{times}
\usepackage{soul}
\usepackage{url}
\usepackage[hidelinks]{hyperref}
\usepackage[utf8]{inputenc}
\usepackage[small]{caption}
\usepackage{graphicx}
\usepackage{array}
\usepackage{amsmath}
\usepackage{amssymb}
\usepackage{amsthm}
\usepackage{booktabs}
\usepackage{multirow}
\usepackage{longtable}
\usepackage{xcolor}
\usepackage[switch]{lineno}
\newtheorem{theorem}{Theorem}
\newtheorem{proposition}{Proposition}

\newtheorem{corollary}{Corollary}
\newcommand{\Tp}{T_{\mathrm{phy}}}
\newcommand{\Tl}{T_{\mathrm{label}}}
\newcommand{\Tpe}[1]{T_{\mathrm{phy},#1}}
\newcommand{\etap}{\eta_{\mathrm{phy}}}
\newcommand{\etal}{\eta_{\mathrm{label}}}
\newcommand{\E}{\mathbb{E}}
\newcommand{\R}{\mathcal{R}}
\newcommand{\disagree}[1]{{\setlength{\fboxsep}{1.5pt}\colorbox{black!14}{\vphantom{0}#1}}}
\newcommand{\figtodo}[1]{}
\ifdefined
\else
\hypersetup{pdfinfo={TemplateVersion={IJCAI.2027.0}}}
\fi

\title{Cheap Physics and Costly Labels in Neural Operators:\\How Much Physics Pretraining Is a Label Worth?}
\author{
Shuo Zhang \and Senwei Liang\footnote{Corresponding author.}\\
\affiliations
Department of Mathematics and Statistics, Texas Tech University
}
\date{}

\begin{document}
\maketitle
\begingroup\renewcommand\thefootnote{}%
\footnotetext{E-mails: \{shuo.zhang, senwei.liang\}@ttu.edu}%
\footnotetext{Code: \href{https://github.com/ShuoZHANG-BOT/physlabel-exchange}{\nolinkurl{github.com/ShuoZHANG-BOT/physlabel-exchange}}}%
\endgroup
\begin{abstract}
Neural operators map partial differential equation (PDE) inputs, such as initial conditions, to solutions. Obtaining accurate labels requires expensive numerical solvers, whereas training on physics residuals is solver-free and cheap, but stalls at a discretization floor from the numerical scheme. To lower solver cost, recent studies combine physics pretraining with label fine-tuning. Yet their trade-off remains unclear and raises a key question: \emph{how much physics pretraining is a label worth?} We develop a spectral analysis of this interaction, quantifying pretraining by the steps needed for label fine-tuning to beat label-only training by a fixed factor. Our analysis shows that label fine-tuning erases pretrained error, including the discretization floor, on label-covered frequencies while leaving uncovered ones unchanged. Required steps thus depend on how fast physics pretraining reduces error on uncovered frequencies. Accordingly, we establish an exchange law showing that adding labels can decrease, leave unchanged, or counterintuitively increase required steps, with a scaling exponent governed by factors such as PDE order and input smoothness. Experiments in a linear reference model reproduce the theoretical scaling exponents. With deep operator models on linear and nonlinear PDEs, we confirm the predicted floors, their removal by labels, and, in most settings, the scaling trends across label counts and resolutions.
\end{abstract}

\section{Introduction}
\label{sec:intro}

Neural operators map PDE inputs, such as initial conditions, to solution trajectories~\cite{li2021fno,lu2021deeponet,kovachki2023neural} using two supervision signals of starkly different cost. Fitting \emph{solver labels} requires running an accurate solver per trajectory, so affordable labels on fine grids are typically few or coarse~\cite{lu2022multifidelity,howard2023multifidelity,li2024mrafno}. Conversely, minimizing \emph{physics residuals} evaluates a discretized PDE without a solver~\cite{wang2021pideeponet,li2024pino}; it is cheap on fine grids, yet physics-only training stalls at the numerical scheme's \emph{discretization floor}.

Recent work combines physics pretraining on cheap residuals with label fine-tuning on scarce solver labels~\cite{zhang2026rethinking}, raising a central question: \emph{how much physics pretraining is a label worth?} Because unlabeled inputs require no solver, physics pretraining cost lies in optimization steps. We define the \emph{physics pretraining budget} as the pretraining steps needed for two-stage training to cut test error by a prescribed factor over label-only training on the same solver labels, and study how this budget scales as more or finer labels are added.

\begin{figure}[t]
\centering
\includegraphics[width=0.82\columnwidth]{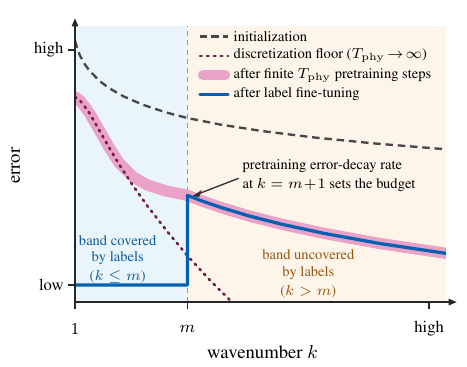}
\caption{Spectral division of labor across wavenumber $k$. Physics pretraining drives per-mode error toward the discretization floor; label fine-tuning removes pretrained error, including the floor, on the covered band ($k\le m$) and leaves the uncovered band ($k>m$) unchanged.}
\label{fig:overview}
\end{figure}

We analyze this trade-off in Fourier space, indexing spatial frequencies by integer wavenumber $k\ge1$ (larger $k$ denoting higher frequency; Fig.~\ref{fig:overview}). In a linear reference model, two-stage risk factorizes at each $k$ into physics pretraining and label fine-tuning factors. When solver labels cover $k\le m$ (the \emph{covered band}), converged label fine-tuning erases all pretrained error---including the discretization floor---on $k\le m$ while leaving the \emph{uncovered band} ($k>m$) intact. Even coarse labels thus beat physics-only training: label fine-tuning removes the floor on resolved low frequencies ($k\le m$), while physics pretraining fits unresolved high frequencies ($k>m$).

Because only $k>m$ contributes to final error, the ratio of two-stage to label-only error follows an asymptotic decay profile once pretraining steps are rescaled by the per-step error-decay rate of physics pretraining at the first uncovered wavenumber $k=m+1$, which thus sets the physics pretraining budget. Since label coverage $m$ grows with coarse grid resolution and with label count, scaling in $m$ translates directly to both.

As solver labels push $m$ higher, the budget can shrink, stay flat, or grow, depending on whether physics pretraining reduces error faster at high or low wavenumbers. Specifically, if this per-step error-decay rate varies with wavenumber $k$ as $k^\gamma$, the budget scales with $m$ as $m^{-\gamma}$, with $\gamma$ set by PDE order and input smoothness (Thm.~\ref{thm:exchange}, Cor.~\ref{cor:square}). For diffusion under implicit Euler with input variance decaying as $k^{-2\alpha}$, $\gamma=4-2\alpha$: doubling $m$ cuts the budget to a quarter at $\alpha=1$ ($\gamma=2$), leaves it flat at $\alpha=2$ ($\gamma=0$), and enlarges it for $\alpha>2$ ($\gamma<0$). When $\alpha>2$, physics pretraining fits low frequencies fastest; once labels erase them, reaching the same relative gain on slower high frequencies takes more steps. Under a fixed absolute error target, adding labels never increases required steps (Sec.~\ref{sec:exchange}).

Linear controls verify the exact factorization and scaling exponents $-\gamma$, and deep models across linear and nonlinear PDEs confirm predicted floors, floor removal, and budget trends.

Our contributions are threefold:
\begin{enumerate}
\item \textbf{Exact two-stage risk factorization.} We factorize two-stage risk at each frequency into physics pretraining and label fine-tuning factors, and prove error erasure on the covered band (Thm.~\ref{thm:factor}, Cor.~\ref{cor:division}).
\item \textbf{Analytical exchange law.} We derive the asymptotic decay profile and power-law scaling of the physics pretraining budget in label coverage under relative and fixed-risk targets (Thm.~\ref{thm:exchange}, Cor.~\ref{cor:square}), verified in the linear reference model.
\item \textbf{Validation across deep operator models.} Across FNO variants and U-Nets under cutoff, coarse, and random labels, we confirm predicted discretization floors, floor removal, and budget trends (including sign reversals).
\end{enumerate}
Proofs, additional results, and experimental details are in Appendices~\ref{app:theory}--\ref{app:setup} of the supplementary material.

\section{Related Work}
\label{sec:related}

\paragraph{Physics-informed and multi-fidelity operator learning.}
Neural networks can replace expensive scientific computations~\cite{liang2024manybody}; neural operators learn PDE solution maps~\cite{li2021fno,lu2021deeponet,kovachki2023neural} across grids via multiscale, factorized, and tensorized models~\cite{wen2022ufno,tran2023ffno,kossaifi2024tfno}. Theory bounds label-only sample cost~\cite{dehoop2022cost,dehoop2023convergence,boulle2023elliptic}, while multi-fidelity and active methods mix coarse and scarce fine labels~\cite{lu2022multifidelity,howard2023multifidelity,li2024mrafno}. Solver-free physics residuals~\cite{raissi2019pinn,wang2021pideeponet,li2024pino} guide active selection~\cite{satheesh2025picore,polanska2026active} or pretrain operators before label fine-tuning to avoid conflicting gradients~\cite{chen2026pino,zhang2026rethinking}, yet prior studies compare budgets empirically without quantifying discretization bias. Here we predict the discretization floor before training, prove its removal on the covered band, and derive an analytical exchange law.

\paragraph{Operator pretraining and neural scaling laws.}
PDE foundation models pretrain on large solver datasets~\cite{subramanian2023foundation,mccabe2024mpp,hao2024dpot,herde2024poseidon}, whereas unsupervised and physics pretraining uses solver-free inputs to save labels~\cite{chen2024dataefficient,zhou2024strategies,zhu2025pimfm,zhang2026rethinking}. Empirical scaling laws relate compute, data, and transfer~\cite{kaplan2020scaling,hoffmann2022chinchilla,hernandez2021transfer}, and solvable spectral models give single-objective power laws~\cite{caponnetto2007optimal,bordelon2020spectrum,maloney2022solvable,bahri2024explaining,bordelon2024dynamical,paquette2024phases} and covariate-shift rates~\cite{wu2022power}. Spectral analyses show that standard networks fit low frequencies first~\cite{rahaman2019spectral,xu2020frequency}, whereas PDE residuals reweight frequency gradients and induce stiffness~\cite{wang2021eigenvector,krishnapriyan2021failure,wang2022ntkpinn,khodakarami2026spectral}. Yet operator pretraining lacks analytical scaling laws: these analyses treat a single training stage, and standard laws assume aligned objectives where more target data always cuts pretraining cost; here PDE residual weights can make labels shrink, preserve, or enlarge the pretraining budget.

\section{Theoretical Analysis}
\label{sec:method}

\begin{figure*}[t]
\centering
\includegraphics[width=\textwidth]{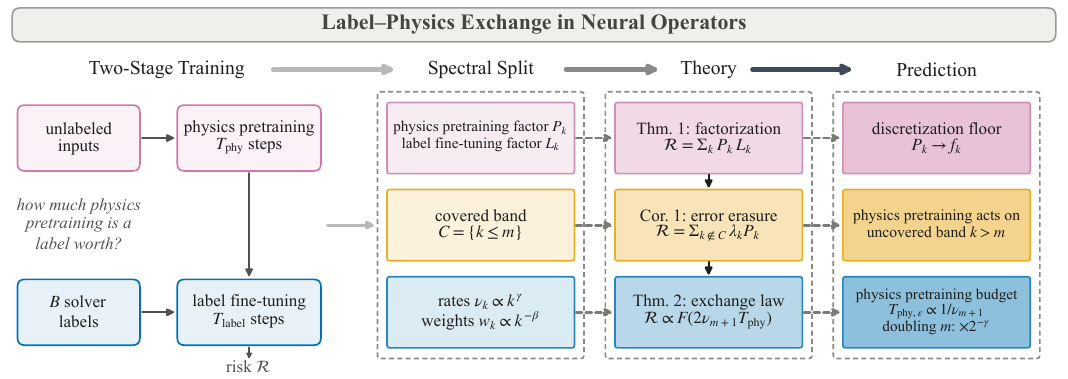}
\caption{From two-stage training to the exchange law. \emph{Left:} physics pretraining followed by label fine-tuning. \emph{Right:} risk factorization by wavenumber (Thm.~\ref{thm:factor}), error erasure on the covered band (Cor.~\ref{cor:division}), and the budget scaling $\Tpe{\varepsilon}\propto m^{-\gamma}$ (Thm.~\ref{thm:exchange}).}
\label{fig:theory}
\end{figure*}

To quantify how much physics pretraining a label is worth, we analyze two-stage training in a linear reference model (Fig.~\ref{fig:theory}). After the problem setup (Sec.~\ref{sec:setup}), we prove that two-stage risk factorizes at each frequency and that label fine-tuning removes error on the covered band (Sec.~\ref{sec:theory}), and then derive the exchange law (Sec.~\ref{sec:exchange}).

\subsection{Problem Setup}
\label{sec:setup}

We learn the solution operator of a time-dependent PDE on a spatial grid of spacing $\Delta x$ over horizon $\tau=N\Delta t$, discretized into $N$ time steps of size $\Delta t$. Write $h=(\Delta x,\Delta t)$ for the space--time mesh size. Given an initial condition $a$ drawn from an input distribution $\mu$, an accurate numerical solver produces the reference trajectory $u_{\mathrm{ref}}(a)=\bigl(u_{\mathrm{ref},0}(a),\ldots,u_{\mathrm{ref},N}(a)\bigr)$ at times $t_n=n\Delta t$, with $u_{\mathrm{ref},0}(a)=a$. A neural operator $u_\theta$ maps $a$ to a predicted trajectory $u_\theta(a)=\bigl(u_{\theta,0}(a),\ldots,u_{\theta,N}(a)\bigr)$ with $u_{\theta,0}(a)=a$. We measure error across the $N$ \emph{output frames} $u_1,\ldots,u_N$ in the discrete space--time norm $\|u\|_h^2=\Delta t\sum_{n=1}^N\|u_n\|^2$, where $\|\cdot\|$ is the discrete spatial $L^2$ norm (for a scalar sequence $v\in\mathbb C^N$, $\|v\|_h^2=\Delta t\sum_{n=1}^N|v_n|^2$).

\paragraph{Two-stage training.}
Training first runs $\Tp$ steps of physics pretraining on unlabeled inputs and then $\Tl$ steps of label fine-tuning on $B$ solver labels $\{(a_i,u_{\mathrm{ref}}(a_i))\}_{i=1}^B$. The two stages sequentially minimize
\begin{equation}
\begin{aligned}
\mathcal L_{\mathrm{phy}}(\theta)
&=
\frac12\,\E_{a\sim\mu}
\bigl\|r_h(u_\theta(a))\bigr\|_h^2,\\
\mathcal L_{\mathrm{label}}(\theta)
&=
\frac{1}{2B}\sum_{i=1}^{B}
\bigl\|u_\theta(a_i)
-u_{\mathrm{ref}}(a_i)\bigr\|_h^2 .
\end{aligned}
\label{eq:losses}
\end{equation}
Here $r_h$ is a discretized physics residual evaluated on $u_\theta(a)$; evaluating $r_h$ requires no solver.

\paragraph{Discretization floor.}
When $r_h(u)=0$ admits a unique discrete solution $u_h(a)$ per input $a$, the error splits into
\begin{equation}
u_\theta-u_{\mathrm{ref}}
=
\underbrace{u_\theta-u_h}_{\text{optimization error}}
+
\underbrace{u_h-u_{\mathrm{ref}}}_{\text{discretization bias}} .
\label{eq:setup_bias}
\end{equation}
When physics pretraining converges ($u_\theta\to u_h$), the optimization error vanishes. The remaining test error is the \emph{discretization floor} $\E_{a\sim\mu}\bigl\|u_h(a)-u_{\mathrm{ref}}(a)\bigr\|_h^2$.

\paragraph{Linear reference model.}
To track both training stages in closed form, we specialize to a linear PDE and a linear model. Consider a linear evolutionary PDE $\partial_t u=\mathcal A u$ on a periodic domain, where $\mathcal A$ is diagonal in an orthonormal Fourier basis $\{e^{ikx}\}_{k=1}^K$ with eigenvalues $\sigma_k\in\mathbb C$, i.e., $\mathcal A e^{ikx}=\sigma_k e^{ikx}$. Over one step $\Delta t$, the exact PDE and a one-step numerical scheme (with stability function $R$) scale mode $k$ by $q_k=e^{\sigma_k\Delta t}$ and $\tilde q_k=R(\sigma_k\Delta t)$. Over $n$ steps ($t_n=n\Delta t$), repeated application scales mode $k$ by their $n$th powers $q_k^n=e^{\sigma_k t_n}$ and $\tilde q_k^n=R(\sigma_k\Delta t)^n$. We expand each initial condition $a\sim\mu$ as $a(x)=\sum_{k=1}^K\hat a_ke^{ikx}$, write $\hat a=(\hat a_1,\ldots,\hat a_K)^\top\in\mathbb C^K$, and assume uncorrelated zero-mean Fourier coefficients of variance $\lambda_k>0$:
\[
\E[\hat a_k]=0,
\qquad
\E[\hat a_k\overline{\hat a_l}]
=\lambda_k\delta_{kl},
\]
where $\overline{\hat a_l}$ denotes complex conjugation, $\delta_{kl}$ is the Kronecker delta, and $\Lambda=\operatorname{diag}(\lambda_1,\ldots,\lambda_K)$ is the input covariance.

In our unconstrained \emph{Dense} linear reference model, for $n=1,\ldots,N$, each frame $u_{\theta,n}(a)$ has Fourier expansion $\sum_{k=1}^K\hat u_{k,n}e^{ikx}$. Its coefficients map $\hat a$ linearly via weights $\theta_{kl,n}\in\mathbb C$:
\[
\hat u_{k,n}
=
\sum_{l=1}^{K}\theta_{kl,n}\hat a_l .
\]
Since $u_{\mathrm{ref},n}(a)$ has Fourier coefficients $q_k^n\hat a_k$, this model contains the exact operator at $\theta_{kl,n}^\star=\delta_{kl}q_k^n$, and both $\mathcal L_{\mathrm{phy}}$ and $\mathcal L_{\mathrm{label}}$ are quadratic in $\theta$. We fix $\theta_{kl,0}=\delta_{kl}$ and update $\theta_{kl,n}$ for $n=1,\ldots,N$ by gradient descent (GD) in both stages, with superscript $(j)$ denoting GD step $j$. At $j=0$, we initialize at \emph{persistence}, where every predicted frame equals the input: $\theta_{kl,n}^{(0)}=\delta_{kl}$ and $\hat u_{k,n}^{(0)}=\hat a_k$.

Let $E_n=(E_{kl,n})\in\mathbb C^{K\times K}$ with $E_{kl,n}=\theta_{kl,n}-\delta_{kl}q_k^n$ denote the error matrix at frame $n$. By Parseval's identity, the test risk $\R_h(E)=\E_{a\sim\mu}\|u_\theta(a)-u_{\mathrm{ref}}(a)\|_h^2$ is
\begin{equation}
\R_h(E)
=
\Delta t\sum_{n=1}^{N}
\operatorname{tr}(E_n\Lambda E_n^*),
\label{eq:risk_grid}
\end{equation}
where $E_n^*$ denotes the conjugate transpose of $E_n$.

\subsection{Exact Factorization of the Two-Stage Risk}
\label{sec:theory}
\label{sec:labels}

\paragraph{Error after physics pretraining.}
For a one-step scheme with multiplier $\tilde q_k$, the $k$th Fourier coefficient of the residual $r_h(u_\theta(a))$ at step $n\in\{0,\ldots,N-1\}$ is $c_k(\hat u_{k,n+1}-\tilde q_k\hat u_{k,n})/\Delta t$, where $c_k\neq0$ is a scheme-dependent factor (e.g., $c_k=1-\sigma_k\Delta t$ for implicit Euler). This residual vanishes on the scheme trajectory $\hat u_{h,k,n}=\tilde q_k^n\hat a_k$. Substituting $\hat u_{k,n}=\sum_{l=1}^K\theta_{kl,n}\hat a_l$ into $\mathcal L_{\mathrm{phy}}(\theta)$ and using $\E[\hat a_k\overline{\hat a_l}]=\lambda_k\delta_{kl}$ decouples all $(k,l)$ pairs. From persistence, off-diagonal weights stay at $\theta_{kl,n}=0$ for $k\neq l$, while each diagonal weight $\theta_{kk,n}$ is driven toward $\tilde q_k^n$; see App.~\ref{app:theory}. As in Eq.~\eqref{eq:setup_bias}, we insert the scheme multiplier $\tilde q_k^n$ into mode $k$'s error $E_{kk,n}=\theta_{kk,n}-q_k^n$ to write $E_{kk,n}=v_{k,n}+d_{k,n}$, where $v_{k,n}=\theta_{kk,n}-\tilde q_k^n$ is the deviation from the scheme solution and $d_{k,n}=\tilde q_k^n-q_k^n$ is the discretization bias. Collect $v_k=(v_{k,1},\ldots,v_{k,N})^\top$ and $d_k=(d_{k,1},\ldots,d_{k,N})^\top$ in $\mathbb C^N$, with $v_{k,0}=0$ since $\theta_{kk,0}=\tilde q_k^0=1$. Because $\tilde q_k^{n+1}=\tilde q_k\tilde q_k^n$, the scheme terms cancel in the residual, and mode $k$'s physics loss reduces to $\frac12\lambda_k|c_k|^2\|\tilde D_kv_k\|_h^2$ for $\tilde D_k:\mathbb C^N\to\mathbb C^N$ given by
\[
(\tilde D_kv_k)_n
=
\frac{v_{k,n+1}-\tilde q_kv_{k,n}}{\Delta t},
\qquad n=0,\ldots,N-1.
\]
At persistence, $\theta_{kk,n}^{(0)}=1$, so $v_k$ starts at the initial gap $\tilde g_k:=v_k^{(0)}\in\mathbb C^N$ from the scheme solution, with entries $\tilde g_{k,n}=1-\tilde q_k^n$. Each GD step of size $\etap$ (absorbing $\Delta t$) updates $v_k^{(j+1)}=(I-\etap H_k)v_k^{(j)}$ with curvature matrix $H_k=\lambda_k|c_k|^2\tilde D_k^*\tilde D_k\in\mathbb C^{N\times N}$. After $\Tp$ steps, the pretrained error matrix is diagonal, $E_n(\Tp)=\operatorname{diag}\bigl(h_{1,n}(\Tp),\ldots,h_{K,n}(\Tp)\bigr)$, where $h_k(\Tp)=\bigl(h_{k,1}(\Tp),\ldots,h_{k,N}(\Tp)\bigr)^\top\in\mathbb C^N$ equals $d_k+v_k^{(\Tp)}$:
\begin{equation}
h_k(\Tp)
=
\underbrace{d_k}_{\text{discretization bias}}
+
\underbrace{(I-\etap H_k)^{\Tp}\tilde g_k}
_{\text{optimization error}}.
\label{eq:split_error}
\end{equation}

\paragraph{Error after label fine-tuning.}
Let $\{a_i\}_{i=1}^B$ have Fourier vectors $\hat a_i\in\mathbb C^K$ and empirical covariance $\widehat\Lambda_B=\frac1B\sum_{i=1}^B\hat a_i\hat a_i^*\in\mathbb C^{K\times K}$. Frame $n$'s error on $a_i$ has Fourier vector $E_n\hat a_i$, so Parseval's identity gives $\mathcal L_{\mathrm{label}}(E)=\frac{\Delta t}{2}\sum_{n=1}^N\operatorname{tr}(E_n\widehat\Lambda_BE_n^*)$. Each GD step of size $\etal$ (absorbing $\Delta t$) updates $E_n\mapsto E_n(I-\etal\widehat\Lambda_B)$. Starting from $E_n(\Tp)$, $\Tl$ steps yield $E_n(\Tp,\Tl)=E_n(\Tp)M_{\Tl}$, where
\[
M_{\Tl}=(I-\etal\widehat\Lambda_B)^{\Tl}\in\mathbb C^{K\times K}
\]
acts identically across all $N$ output frames.

\begin{theorem}[Exact two-stage factorization]
\label{thm:factor}
Initialize the Dense linear reference model at persistence, and run $\Tp$ physics pretraining GD steps on $\mathcal L_{\mathrm{phy}}$ followed by $\Tl$ label fine-tuning GD steps on $\mathcal L_{\mathrm{label}}$ with $B$ noiseless solver labels $\{a_i\}_{i=1}^B$. With $h_k(\Tp)$ in Eq.~\eqref{eq:split_error}, $M_{\Tl}=(I-\etal\widehat\Lambda_B)^{\Tl}$, and standard basis vectors $e_k\in\mathbb C^K$, the test risk for all $\Tp$, $B$, and $\Tl$ satisfies
\begin{equation}
\R_h(\Tp,B,\Tl)
=
\sum_{k=1}^K P_k(\Tp)L_k(B,\Tl),
\label{eq:factor}
\end{equation}
where
\begin{equation}
\begin{gathered}
P_k(\Tp)=\|h_k(\Tp)\|_h^2=\Delta t\sum_{n=1}^{N}|h_{k,n}(\Tp)|^2,
\\
L_k(B,\Tl)=e_k^*M_{\Tl}\Lambda M_{\Tl}^*e_k .
\end{gathered}
\label{eq:factors}
\end{equation}
The physics pretraining factor $P_k$ is independent of solver labels, whereas the label fine-tuning factor $L_k$ is independent of the PDE, scheme, and $\Tp$. Define $f_k:=\|d_k\|_h^2=\Delta t\sum_{n=1}^N|\tilde q_k^n-q_k^n|^2$, the squared trajectory error between the scheme and exact PDE on a unit-variance mode $k$. If $0<\etap<2/\max_k\lambda_{\max}(H_k)$, then $P_k(\Tp)\to f_k$ as $\Tp\to\infty$; since $L_k(B,0)=\lambda_k$, physics-only risk ($\Tl=0$) converges to the discretization floor $\E_{a\sim\mu}\|u_h(a)-u_{\mathrm{ref}}(a)\|_h^2=\sum_{k=1}^K\lambda_kf_k$.
\end{theorem}

Intuitively, $P_k(\Tp)$ is mode $k$'s squared trajectory error per unit input variance after physics pretraining, and $L_k(B,\Tl)$ is mode $k$'s residual input variance after label fine-tuning. Substituting $E_n(\Tp,\Tl)=E_n(\Tp)M_{\Tl}$ into Eq.~\eqref{eq:risk_grid} gives Eq.~\eqref{eq:factor} directly, with no kernel or infinite-width approximation (App.~\ref{app:theory}).

\label{sec:where}
Since $\tilde q_k=R(\sigma_k\Delta t)$ and $q_k=e^{\sigma_k\Delta t}$ are known before training, each mode's floor contribution $\lambda_kf_k$ is computable in advance. For example, for 1D diffusion ($\sigma_k=-Dk^2$) under the Crank--Nicolson (CN) scheme, $R(z)=\frac{1+z/2}{1-z/2}$, resolved modes with $Dk^2\Delta t\ll1\ll Dk^2\tau$ have $f_k\simeq D^3\Delta t^4k^6/576$ (App.~\ref{app:theory}).

\begin{corollary}[Error erasure on the covered band]
\label{cor:division}
Suppose label fine-tuning GD converges ($\Tl\to\infty$) with $0<\etal<2/\lambda_{\max}(\widehat\Lambda_B)$, and let $\Pi_B$ be the orthogonal projector onto $\operatorname{span}\{\hat a_1,\ldots,\hat a_B\}$. Then
\begin{equation}
L_k(B,\infty)
=
e_k^*(I-\Pi_B)\Lambda(I-\Pi_B)e_k.
\label{eq:dense_inf}
\end{equation}
If $\{\hat a_i\}_{i=1}^B$ spans the coordinate subspace $\operatorname{span}\{e_k:k\in C\}$ of a covered band $C\subseteq\{1,\ldots,K\}$, then $L_k(B,\infty)=\lambda_k\mathbf 1\{k\notin C\}$ and
\begin{equation}
\R_h(\Tp,B,\infty)
=
\sum_{k\notin C}\lambda_kP_k(\Tp).
\label{eq:division}
\end{equation}
As $\Tp\to\infty$, this risk converges to the uncovered discretization floor $\sum_{k\notin C}\lambda_kf_k$.
\end{corollary}

\subsection{The Exchange Law}
\label{sec:exchange}

By Corollary~\ref{cor:division}, only uncovered modes set the final risk; we now quantify how many pretraining steps reduce it by a given factor. For a low-pass band $C=\{1,\ldots,m\}$, the highest covered mode $m$ (\emph{label coverage}) sets where uncovered modes begin ($k\ge m+1$). Consider $K$ retained modes on a single output frame ($N=1$; App.~\ref{app:theory} extends all results to $N\ge1$). For $N=1$, $H_k$ reduces to the scalar curvature $\omega_k$ below. For $0<\etap\omega_k<1$, write $1-\etap\omega_k=e^{-\nu_k}$ with per-step decay rate $\nu_k$:
\[
\nu_k=-\log(1-\etap\omega_k),
\qquad
\omega_k=\frac{\lambda_k|c_k|^2}{\Delta t^2}.
\]
When uncovered discretization bias is negligible ($d_{k,1}\approx0$ on $k>m$), Eqs.~\eqref{eq:split_error} and~\eqref{eq:division} give the risk $\R(t,m)$ after $t\ge0$ (continuous) pretraining steps and converged label fine-tuning. Relative to the label-only risk $\R(0,m)$, it is (App.~\ref{app:theory})
\begin{equation}
\frac{\R(t,m)}{\R(0,m)}
=
\frac{\sum_{k>m}w_ke^{-2\nu_kt}}
     {\sum_{k>m}w_k},
\qquad
w_k=\lambda_k|\tilde g_{k,1}|^2.
\label{eq:exchange}
\end{equation}
For target error ratio $\varepsilon\in(0,1)$, the continuous \emph{physics pretraining budget} to reach $\varepsilon\R(0,m)$ is
\begin{equation}
t_\varepsilon(m)
=
\inf\left\{
t\ge0:
\R(t,m)\le\varepsilon\R(0,m)
\right\}.
\label{eq:budget}
\end{equation}
Its integer counterpart is $\Tpe{\varepsilon}(m)=\lceil t_\varepsilon(m)\rceil$.

\begin{theorem}[Exchange law]
\label{thm:exchange}
In the setting of Eqs.~\eqref{eq:exchange}--\eqref{eq:budget} with $K$ retained modes and covered band $\{1,\ldots,m\}$, suppose $w_k\sim C_wk^{-\beta}$ and $\nu_k\sim C_\nu k^\gamma$ on $k>m$, with $C_w,C_\nu>0$, $\beta>1$, and $\gamma\in\mathbb R$. Rescale pretraining steps by the decay rate at the first uncovered mode as $x=2\nu_{m+1}t\ge0$. As $m\to\infty$ with $m/K\to0$, the rescaled risk ratio converges uniformly on compact subsets of $[0,\infty)$ to an $m$-independent decay profile:
\begin{equation}
\begin{gathered}
\frac{\R\bigl(x/(2\nu_{m+1}),m\bigr)}{\R(0,m)}
\to
F_{\beta,\gamma}(x),
\\
F_{\beta,\gamma}(x)
=
(\beta-1)\int_1^\infty
s^{-\beta}e^{-xs^\gamma}\,ds .
\end{gathered}
\label{eq:scaling}
\end{equation}
Consequently, for any target ratio $\varepsilon\in(0,1)$, $2\nu_{m+1}t_\varepsilon(m)\to x_\varepsilon$, where $F_{\beta,\gamma}(x_\varepsilon)=\varepsilon$; equivalently, for $1\ll m\ll K$,
\begin{equation}
t_\varepsilon(m)
=
\frac{x_\varepsilon}{2\nu_{m+1}}
\bigl(1+o(1)\bigr).
\label{eq:exchange_simple}
\end{equation}
For two coverages $m_1<m_2$ at fixed ratio $m_2/m_1$,
\begin{equation}
\frac{t_\varepsilon(m_2)}
     {t_\varepsilon(m_1)}
\sim
\left(\frac{m_2}{m_1}\right)^{-\gamma}.
\label{eq:multiple}
\end{equation}
Thus $t_\varepsilon(m)\propto m^{-\gamma}$: expanding label coverage $m$ reduces the budget when $\gamma>0$, leaves it flat when $\gamma=0$, and increases it when $\gamma<0$.
\end{theorem}

The limit $m\to\infty$ with $m/K\to0$ models the scarce-label, fine-grid regime $1\ll m\ll K$: $m\gg1$ turns the discrete sum over $s_k=k/(m+1)$ into a continuum integral, while $m\ll K$ means solver labels cover a small fraction of the $K$ grid modes, leaving an untruncated tail $s\ge1$. For $1\ll m\ll K$, Eq.~\eqref{eq:scaling} reads $\R(t,m)/\R(0,m)\approx F_{\beta,\gamma}(2\nu_{m+1}t)$: at $t=0$, $\R(0,m)\propto m^{1-\beta}$, whereas at $t>0$, $m$ enters only by rescaling $t$ via $\nu_{m+1}$ at the first uncovered mode $k=m+1$.

Why can adding labels raise the budget when $\gamma<0$? Here $\nu_k$ decreases with $k$, so physics pretraining fits low frequencies faster than high ones. Increasing $m$ lets label fine-tuning erase those fast low frequencies and lowers $\R(0,m)$, so reaching the same relative factor $\varepsilon$ on slower high frequencies takes more steps. By contrast, for a fixed absolute risk target, $\R(t,m)$ is nonincreasing in $m$, so required steps never grow (App.~\ref{app:theory}).

\begin{corollary}[PDE operators and label counts]
\label{cor:square}
Consider a linear PDE $\partial_t u=\mathcal A u$ of spatial order $2p$ with $\sigma_k=-Dk^{2p}$ and $D>0$, an implicit-Euler residual with $c_k=1+Dk^{2p}\Delta t$, and a power-law input spectrum $\lambda_k\propto k^{-2\alpha}$ with $\alpha>1/2$. On a stiff uncovered band ($Dk^{2p}\Delta t\gg1$) with $\etap\omega_k\ll1$, we have $w_k\propto\lambda_k\propto k^{-2\alpha}$ and $\nu_k\approx\etap\omega_k\propto\lambda_k k^{4p}$, so Theorem~\ref{thm:exchange} holds with
\begin{equation}
\beta=2\alpha
\qquad\text{and}\qquad
\gamma=4p-2\alpha.
\label{eq:gamma}
\end{equation}
For real-valued 1D fields (two real Fourier modes, $\cos kx$ and $\sin kx$, per wavenumber $k\ge1$), $B$ \emph{cutoff labels}, whose inputs are low-pass filtered to $k\le B/2$, cover $m=B/2$ wavenumbers, so the physics pretraining budget scales as $t_\varepsilon\propto B^{2\alpha-4p}$: adding labels reduces the budget when $\alpha<2p$, leaves it flat when $\alpha=2p$, and increases it when $\alpha>2p$.
\end{corollary}

The budget trend reverses above $\alpha=2p$: at $\alpha=2$ for diffusion ($p=1$) and $\alpha=4$ for hyper-diffusion ($p=2$). Conversely, under flat residual weights $|c_k|=1$---such as the zero-floor \emph{matched residual} $(\hat u_{k,n+1}-q_k\hat u_{k,n})/\Delta t$ in App.~\ref{app:methods}---we have $\nu_k\propto\lambda_k\propto k^{-2\alpha}$, so $\gamma=-2\alpha<0$ and the budget rises with $B$ for all $\alpha>1/2$.

\begin{figure*}[t]
\centering
\begin{minipage}[t]{0.55\textwidth}
\vspace{0pt}
\centering
\includegraphics[width=\linewidth]{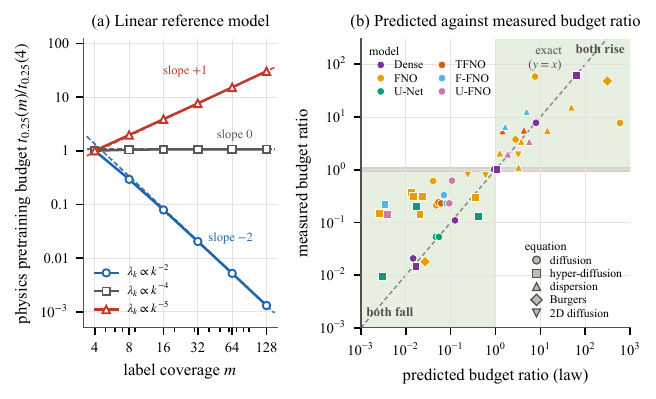}
\caption{Tests of the exchange law. (a)~Normalized budget $t_{0.25}(m)/t_{0.25}(4)$ vs.\ label coverage $m$ in the Dense linear reference model on 1D diffusion; dashed lines are the theoretical slopes. (b)~Measured vs.\ predicted budget ratios $\Tpe{0.25}(B_{\max})/\Tpe{0.25}(B_{\min})$, one point per setting; points in the green quadrants change by more than $10\%$ in the predicted direction.}
\label{fig:exchange_main}
\end{minipage}\hfill
\begin{minipage}[t]{0.425\textwidth}
\vspace{0pt}
\centering
\small
\setlength{\tabcolsep}{3pt}
\renewcommand{\arraystretch}{1.3}
\resizebox{\linewidth}{!}{%
\begin{tabular}{lcc@{\hspace{10pt}}ccccc}
\toprule
 & & Cutoff & \multicolumn{5}{c}{Coarse labels} \\
\cmidrule(l){4-8}
Problem & Law & FNO & FNO & F-FNO & U-Net & TFNO & U-FNO \\
\midrule
\multicolumn{8}{l}{Controlled benchmarks (input spectrum $\lambda_k\propto k^{-2}$)} \\
Burgers & 0.027 & 0.018 & 0.32 & \disagree{19} & 0.040 & 0.14 & 0.63 \\
Dispersion & 4.3 & 3.45 & 13.7 & 7.3 & $\ge2.8$ & 7.2 & 14.3 \\
Advection & 98 & 1.54 & 2.9 & 1.7 & $\ge2.0$ & \disagree{1.07} & 9.7 \\
Reaction-diffusion & 64 & $\ge1.7$ & 1.45 & 2.2 & 1.15 & \disagree{0.93} & 2.06 \\
Compressible flow & $\uparrow$ & 2.7 & 1.9 & \disagree{0.76} & \disagree{0.58} & 1.11 & 4.85 \\
\midrule
\multicolumn{8}{l}{Native benchmarks (PDEBench data)} \\
Advection & $\uparrow$ & \disagree{0.028} & 2.7 & 5.5 & 1.6 & \disagree{0.58} & 1.66 \\
Burgers & $\uparrow$ & 3.3 & 3.3 & 38 & -- & $\ge1.8$ & 11 \\
Reaction-diffusion & $\uparrow$ & 429 & $\ge6.3$ & $\ge43$ & $\ge4.3$ & -- & $\ge348$ \\
Compressible flow & $\uparrow$ & 9.7 & 5.2 & \disagree{0.53} & -- & $\ge4.6$ & 1.24 \\
\bottomrule
\end{tabular}}
\captionof{table}{Ratio of the physics pretraining budget $\Tpe{0.25}$ at the largest to the smallest $B$ (cutoff labels) or $N_c$ (coarse labels). \emph{Law}: prediction of the exchange law ($\uparrow$: a rise is predicted). $\ge$: lower bound; \text{--}: target not reached; \disagree{gray}: disagrees with the predicted direction.}
\label{tab:nonlinear}
\end{minipage}
\end{figure*}

\section{Experiments}
\label{sec:experiments}
Our theory makes three predictions in a decoupled linear setting: how the physics pretraining budget scales with label coverage, where physics-only training stalls, and on which frequencies label fine-tuning erases error. Our experiments test these predictions beyond that setting, in deep operator models trained with adaptive optimizers and on nonlinear PDEs. Section~\ref{sec:exp_exchange} examines the exchange law. \textbf{Q1:} Does it hold at finite label coverage under its exact assumptions? \textbf{Q2:} Does it still predict how the budget changes with labels in deep operator models? \textbf{Q3:} Does its predicted direction carry over to nonlinear PDEs and benchmark data? Section~\ref{sec:exp_floor} examines the underlying spectral mechanisms. \textbf{Q4:} Can the discretization floor of physics-only training be computed before training? \textbf{Q5:} Does label fine-tuning remove the floor only on the band covered by labels? \textbf{Q6:} Is floor removal governed by label coverage or by label count?

\subsection{Experimental Setup}
\label{sec:exp_setup}
\paragraph{Benchmarks.}
We evaluate on two groups of benchmarks (App.~\ref{app:benchmarks}). \emph{Controlled benchmarks} sample initial conditions from Gaussian random fields (GRFs) with a prescribed power spectrum $\lambda_k\propto k^{-2\alpha}$, and cover linear APEBench problems~\cite{koehler2024apebench}, the nonlinear Burgers equation, and three PDEBench equations. \emph{Native benchmarks} use the datasets released by PDEBench~\cite{takamoto2022pdebench}.

\paragraph{Models and training.}
We use the Dense linear model as a reference and evaluate six deep operator models: FNO~\cite{li2021fno}, linear FNO, TFNO~\cite{kossaifi2024tfno}, F-FNO~\cite{tran2023ffno}, U-FNO~\cite{wen2022ufno}, and a periodic U-Net~\cite{ronneberger2015unet}. Two-stage training first pretrains a model on physics residuals over unlabeled inputs and then fine-tunes it on solver labels with Adam~\cite{kingma2015adam}. By default, physics pretraining also uses Adam (\emph{Adam FNO}). To test dynamics without adaptive step-size scaling, we also pretrain a linear FNO with momentum SGD (\emph{GD-type FNO}). Architectures and training recipes are given in App.~\ref{app:training}.

\paragraph{Solver labels.}
We compare three solver-label protocols that differ in which wavenumbers they cover (App.~\ref{app:methods}). An input $a_i\sim\mu$ that retains all Fourier modes is called \emph{unfiltered}. \emph{Random labels} supervise fine-grid trajectories from $B$ unfiltered inputs and thus excite all modes. \emph{Cutoff labels} low-pass filter $B$ inputs to $k\le B/2$ before solving on the fine grid, so $m=B/2$. \emph{Coarse labels} keep inputs unfiltered and supervise only the modes $k\le N_c/2$ of each trajectory ($N_c$ subsampled grid points on native PDEBench data), so we set $m=N_c/2$.

\paragraph{Baselines and physics pretraining budget.}
We compare two-stage training against \emph{physics-only} training ($\Tl=0$) and \emph{label-only} training ($\Tp=0$) on the same solver labels; all models are evaluated on fine-grid trajectories from unfiltered test inputs $a\sim\mu$. We measure the physics pretraining budget of Eq.~\eqref{eq:budget} at $\varepsilon=0.25$, relative to the label-only error at the same $B$ or $N_c$, by running identical label fine-tuning from checkpoints saved throughout physics pretraining (App.~\ref{app:metrics}); we write $\Tpe{0.25}(B)$ when varying $B$.

\begin{figure*}[t]
\centering
\includegraphics[width=\textwidth]{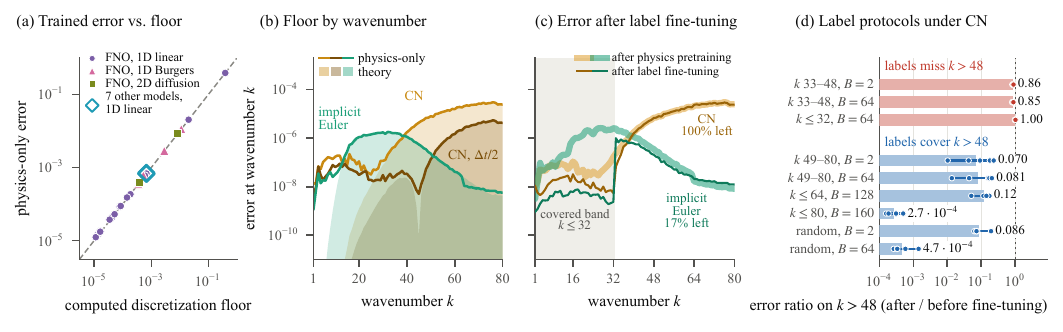}
\caption{Discretization floors and their removal by label fine-tuning. (a)~Physics-only error vs.\ the computed floor $\sum_k\lambda_kf_k$. (b)~Measured FNO error spectra (lines) vs.\ predicted floors $\lambda_kf_k$ (shading) on 1D hyper-diffusion. (c)~Error spectra before and after fine-tuning on $B=64$ cutoff labels covering $k\le32$. (d)~Ratio of error on $k>48$ after to before fine-tuning under CN (bars: geometric means; dots: five seeds).}
\label{fig:mech}
\end{figure*}

\subsection{Evaluating the Exchange Law}
\label{sec:exp_exchange}
We test how $\Tpe{0.25}$ scales with label coverage $m$ across label count $B$ and label resolution $N_c$ (Thm.~\ref{thm:exchange}), from the linear reference model to deep operator models.

\paragraph{Exact exchange law (Q1).}
We first examine whether the exchange law, an asymptotic statement ($m\to\infty$, $m/K\to0$), already holds at finite label coverage. To isolate this question, we test Theorem~\ref{thm:exchange} and Corollary~\ref{cor:square} on 1D diffusion ($p=1$) under their exact assumptions (App.~\ref{app:controls_setting}): the Dense linear reference model with $K=2^{22}$ modes and $N=1$ is trained by plain GD on a zero-floor residual ($d_k=0$) with implicit-Euler weights $|c_k|=1+Dk^2\Delta t$, followed by converged label fine-tuning on cutoff labels covering $k\le m$. Under input variance $\lambda_k=k^{-2\alpha}$, Corollary~\ref{cor:square} gives $\gamma=4-2\alpha$, so the law predicts $t_{0.25}(m)\propto m^{2\alpha-4}$: for $\lambda_k=k^{-2}$, $k^{-4}$, and $k^{-5}$, doubling $m$ should multiply the budget by $0.25$, $1$, and $2$. As shown in Fig.~\ref{fig:exchange_main}a, the measured budgets follow all three regimes: doubling $m$ from $64$ to $128$ multiplies $t_{0.25}(m)$ by $0.252$, $1.000$, and $1.993$. Thus, under its assumptions, the asymptotic law is already accurate at moderate coverage and reproduces all three budget regimes.

\paragraph{Deep operator models (Q2).}
We next test whether the law still predicts the budget trend in deep operator models, which depart from these assumptions: grids are finite, Adam rescales per-parameter steps, and shared layers couple frequencies. To obtain predictions, we evaluate the two-stage risk of Thm.~\ref{thm:factor} directly on each finite grid (App.~\ref{app:exchange_protocol}) and compare the predicted budget ratio $\Tpe{0.25}(B_{\max})/\Tpe{0.25}(B_{\min})$ across cutoff label counts $B$ from $4$ to $64$ with the measured one (App.~\ref{app:exchange}). As shown in Fig.~\ref{fig:exchange_main}b, across PDEs, input spectra $\lambda_k\propto k^{-2\alpha}$, and models, most runs match the predicted direction and track the diagonal. Two contrasts show what sets this direction. The first is PDE order $2p$: under one input spectrum $\lambda_k\propto k^{-4}$ with $\alpha=2$ and implicit Euler, Corollary~\ref{cor:square} gives $\gamma=4p-2\alpha$. For diffusion ($p=1$), $\gamma=0$ asymptotically, and non-stiff low modes tilt the finite-grid prediction up to $3.0\times$; for hyper-diffusion ($p=2$), $\gamma=4>0$, and the law predicts $0.022\times$. Measured GD-type FNO budgets follow this split: they rise $3.75\times$ on diffusion and fall to $0.14\times$ on hyper-diffusion. The second is the residual weighting, tested on the frequency-coupling models TFNO, F-FNO, U-FNO, and periodic U-Net. Under $\lambda_k\propto k^{-2}$ with implicit Euler, where $\gamma>0$, all four drop to $\le0.62\times$ on diffusion and hyper-diffusion. Conversely, on dispersion with the matched residual ($|c_k|=1$, so $\gamma=-2\alpha<0$), TFNO, F-FNO, and U-FNO all rise as predicted, by $3.42$--$12.6\times$ vs.\ $4.3\times$ from the law. Thus, in most settings the law predicts whether added coverage shrinks or enlarges the budget across models and optimizers, while measured magnitudes can differ from the prediction by several fold.

\paragraph{Nonlinear dynamics and benchmark data (Q3).}
Finally, because the law is derived for linear PDEs with GRF inputs, we test whether its predicted direction extends to nonlinear dynamics and benchmark data. Table~\ref{tab:nonlinear} reports budget ratios from $B$ or $N_c=4$ to $64$ on controlled PDEs at $\lambda_k\propto k^{-2}$ ($\alpha=1$); on native PDEBench datasets, $B$ runs from $4$ to $64$ and $N_c$ from $8$ to $128$ ($8$ to $64$ on compressible flow; App.~\ref{app:exchange}). As in Fig.~\ref{fig:exchange_main}b, a run agrees in direction when its budget changes by more than $10\%$ toward the predicted side ($<0.90$ for a predicted drop and $>1.10$ for a predicted rise); gray cells do not agree, $\ge$ marks a lower bound obtained by dividing the $10^5$-step cap by the small-coverage budget when the large-coverage run exceeds the cap, and `--' marks an unreached $0.25\times$ target. We first consider viscous Burgers ($u_t+uu_x=\nu u_{xx}$, $\nu=0.02$) under implicit Euler, where second-order viscosity ($p=1$) predicts a sign flip at $\alpha=2$. With cutoff labels, the Adam FNO budget drops to $0.018\times$ for $\lambda_k\propto k^{-2}$ at $\alpha=1$, vs.\ $0.027\times$ from the linearized law, and rises $48\times$ for smoother inputs with $\lambda_k\propto k^{-6}$ at $\alpha=3$, vs.\ $310\times$ from the law, in every seed. Under coarse labels ($k\le N_c/2$), four of five models also drop on Burgers at $\lambda_k\propto k^{-2}$ (all except F-FNO). Every other row in Table~\ref{tab:nonlinear} uses the matched residual ($|c_k|=1$, so $\gamma<0$), which predicts rising budgets---quantified via Eq.~\eqref{eq:exchange} on single-channel controlled PDEs and marked $\uparrow$ on multi-channel compressible flow and non-GRF PDEBench data. Thus, most entries in Table~\ref{tab:nonlinear} follow the predicted direction (gray cells mark the exceptions; App.~\ref{app:exchange}), so the law's direction extends to nonlinear dynamics and benchmark data in most settings.

\subsection{Spectral Mechanisms}
\label{sec:exp_floor}
Two mechanisms underlie the exchange law: physics pretraining converges to a predictable per-mode discretization floor $\lambda_kf_k$ (Sec.~\ref{sec:where}), and label fine-tuning erases error on the covered band while leaving uncovered modes intact (Cor.~\ref{cor:division}). We test both below.

\paragraph{Predicting the discretization floor (Q4).}
We first examine whether the error at which physics-only training stalls can be computed before training. Theorem~\ref{thm:factor} predicts that this error is the discretization floor $\sum_k\lambda_kf_k$. As shown in Fig.~\ref{fig:mech}a, across 22 FNO physics-only runs spanning PDEs, schemes, $\Delta t$, input spectra, and dimensions, test error stays within $12\%$ of the analytical floor on linear PDEs and within $16\%$ of Newton-solved floors on Burgers, over floors from $10^{-5}$ to $0.4$. Changing the architecture leaves the floor in place: on hyper-diffusion under CN, all eight tested model variants converge to $1.00$--$1.08\times$ the same floor (App.~\ref{app:floor}). Theory also predicts where the floor sits in frequency (Fig.~\ref{fig:mech}b): CN leaves undamped oscillations at high modes ($94\%$ of the floor at $k>48$), whereas implicit Euler damps stiff high modes and places the floor at $k=17$--$48$. Thus, physics-only accuracy is set by the numerical scheme, not by the model architecture, and $\lambda_kf_k$ gives both the size of the floor and its wavenumber band before training.

\paragraph{Removing the discretization floor (Q5).}
We next test whether label fine-tuning removes this floor only on the covered band, as Corollary~\ref{cor:division} predicts. Since CN and implicit Euler place the floor in different bands on hyper-diffusion, the same $B=64$ cutoff labels covering $k\le32$ should give opposite outcomes. As shown in Fig.~\ref{fig:mech}c, fine-tuning lowers error only on $k\le32$ under both schemes: it misses the high-frequency CN floor and leaves $\approx100\%$ of pretrained error, yet overlaps the implicit-Euler floor and cuts error to $17\%$ (App.~\ref{app:labels}). Thus, the same labels remove the floor under one scheme and leave it under the other, depending on whether the covered band contains the floor.

\paragraph{Covering the floor band (Q6).}
Finally, we test whether floor removal depends on which band the labels cover or on how many trajectories are labeled. To separate the two, we fix the CN floor on $k>48$ and use \emph{band-limited labels}, which band-pass filter the inputs $a_i$ to a fixed band at any $B$. As shown in Fig.~\ref{fig:mech}d, labels that miss $k>48$ leave at least $85\%$ of the error there even at $B=64$, whereas labels that cover $k>48$---band-limited to $k=49$--$80$ or unfiltered random---cut it below $9\%$ already at $B=2$, and extending cutoff labels to $k\le80$ cuts it to $2.7\times10^{-4}$. Thus, label fine-tuning removes the discretization floor when solver labels cover the scheme's floor band, even with $B=2$ trajectories, whereas adding trajectories outside that band leaves the floor intact.

\section{Conclusion}
We studied how solver labels trade off against physics pretraining in neural operators. In our linear reference model, two-stage risk factorizes by frequency: label fine-tuning erases pretrained error---including the discretization floor---on the covered band, and uncovered modes set final risk. The decay rate at the first uncovered wavenumber sets the physics pretraining budget, which shrinks, stays flat, or grows with labels depending on PDE order and input smoothness. Experiments support these predictions; extending the law from the direction of budget change to its magnitude under adaptive optimizers and nonlinear dynamics is left to future work.

\clearpage
\bibliographystyle{named}
\bibliography{references}


\clearpage
\onecolumn
\appendix
\setcounter{figure}{0}\renewcommand{\thefigure}{S\arabic{figure}}\renewcommand{\theHfigure}{S\arabic{figure}}
\setcounter{table}{0}\renewcommand{\thetable}{S\arabic{table}}\renewcommand{\theHtable}{S\arabic{table}}
\setcounter{equation}{0}\renewcommand{\theequation}{S\arabic{equation}}\renewcommand{\theHequation}{S\arabic{equation}}
\setcounter{corollary}{0}\renewcommand{\thecorollary}{S\arabic{corollary}}\renewcommand{\theHcorollary}{S\arabic{corollary}}
\setcounter{proposition}{0}\renewcommand{\theproposition}{S\arabic{proposition}}\renewcommand{\theHproposition}{S\arabic{proposition}}
\begin{center}
{\Large\bf Supplementary Material\par}
\vspace{4pt}
{\large Cheap Physics and Costly Labels in Neural Operators:\\ How Much Physics Pretraining Is a Label Worth?\par}
\end{center}
\noindent This supplement contains proofs (Appendix~\ref{app:theory}), additional results (Appendix~\ref{app:results}), and experimental details (Appendix~\ref{app:setup}). Numbers with the prefix S refer to this supplement; all other section, equation, theorem, figure, and table numbers, and all citations, refer to the main paper.
\section{Proofs}
\label{app:theory}
This appendix proves the results of Sec.~\ref{sec:method}. We first extend the linear reference model, prove the risk factorization and error erasure (Thm.~\ref{thm:factor}, Cor.~\ref{cor:division}), and state the factorization under coarse labels (Prop.~\ref{prop:coarse}). We then characterize the discretization floor and cross-frequency transfer during label fine-tuning. Finally, we prove the exchange law (Thm.~\ref{thm:exchange}, Cor.~\ref{cor:square}) and extend it to several output frames.

\paragraph{Subspace models.} We first widen the linear reference model so that one proof covers the Dense model and its restrictions. For each output mode $k$, a subspace linear reference model predicts $\hat u_{k,n}=\vartheta_{k,n}U_k^*\hat a$, where the columns of $U_k$ form an orthonormal basis of an input subspace containing the Fourier coordinate vector $e_k$ and $\vartheta_{k,n}$ is a free row vector; its coefficients on the input modes are $\theta_{k\cdot,n}=\vartheta_{k,n}U_k^*$. The Dense linear reference model of Sec.~\ref{sec:setup} corresponds to $U_k=I$. Persistence initialization sets $\vartheta_{k,n}^{(0)}=z_k^*$ with $z_k=U_k^*e_k$; GD acts on the coefficients across output frames $n=1,\ldots,N$ in the discrete space--time inner product, with $\theta_{kl,0}=\delta_{kl}$ fixed. The factorization of Thm.~\ref{thm:factor} holds for every $U_k$ in this family.

Besides the Dense parameterization, the proofs and controls below also use the \emph{Diag} linear reference model ($U_k=e_k$), in which each output mode depends only on the corresponding input mode ($\theta_{kl,n}=\delta_{kl}\vartheta_{k,n}$). Under converged label fine-tuning, its label fine-tuning factor is
\begin{equation}
L_k^{\mathrm{Diag}}(B,\infty)=\lambda_k\mathbf 1\{\hat\lambda_{B,k}=0\},\qquad \hat\lambda_{B,k}=\frac{1}{B}\sum_{i=1}^{B}|\hat a_{i,k}|^2,
\label{eq:diag_inf}
\end{equation}
so a single solver label whose input excites mode $k$ identifies it.

\paragraph{Residual operator.}
With the initial state fixed and perturbations satisfying $v_0=0$, define for mode $k$
\[
(\tilde D_kv)_n=\frac{v_{n+1}-\tilde q_kv_n}{\Delta t},\qquad n=0,\dots,N-1,
\qquad
\tilde Q_k=\tilde D_k^*\tilde D_k\succ0 .
\]
Mode $k$'s physics residual relative to the scheme solution is $c_k\tilde D_kv$ with $c_k\neq0$; for implicit Euler $c_k=1-\sigma_k\Delta t$, and for Crank--Nicolson (CN) $c_k=1-\sigma_k\Delta t/2$.

The optimization coordinates are the trajectory coefficients $\theta_{kl,n}$. Reparameterizing $\theta$ changes the metric in which finite GD steps are taken, without altering the set of representable operators. Constant factors from loss normalization are absorbed into the step sizes $\etap$ and $\etal$.

\paragraph{Hard-initial-condition parameterization.}
Our deep operator models enforce the initial condition through $u_{\theta,n}(a)=a+t_nG_{\theta,n}(a)$ (App.~\ref{app:training}), so we check that the factorization survives this parameterization. Suppose instead that $\theta_{kl,n}=\delta_{kl}+t_nW_{kl,n}$ and GD acts on $W$. By the chain rule, the update at output frame $n$ is scaled by $t_n^2$. Writing $S=\mathrm{diag}(t_1,\dots,t_N)$, one step of each stage becomes
\[
v_k\mapsto(I-\etap S^2H_k)\,v_k,
\qquad
E_n\mapsto E_n\bigl(I-\etal\,t_n^2\widehat\Lambda_B\bigr).
\]
The factorization then holds at each output frame,
\[
\R_h=\sum_{k=1}^{K}\Delta t\sum_{n=1}^{N}|h_{k,n}|^2\,z_k^*M_{k,n,\Tl}(U_k^*\Lambda U_k)M_{k,n,\Tl}^*z_k,
\]
with $M_{k,n,\Tl}=(I-\etal  t_n^2U_k^*\widehat\Lambda_BU_k)^{\Tl}$ and $h_k(\Tp)=d_k+(I-\etap S^2H_k)^{\Tp}\tilde g_k$. Both stage limits remain unchanged: physics pretraining still converges to $d_k$ (Cor.~\ref{cor:optinv} with $A_k=S^2$), and $M_{k,n,\infty}$ converges to the same projection for every $n$. For $N=1$, $S=\Delta t\,I$ is a scalar absorbed into the step sizes, leaving Thm.~\ref{thm:exchange} unchanged.

\paragraph{Finite-step physics pretraining dynamics.}
Persistence initialization yields the initial error $E^{(0)}_{kl,n}=\delta_{kl}(1-q_k^n)$. Recall $d_{k,n}=\tilde q_k^n-q_k^n$ and $\tilde g_{k,n}=1-\tilde q_k^n$, so $1-q_k^n=d_{k,n}+\tilde g_{k,n}$.

Under diagonal input covariance, the physics pretraining loss $\mathcal L_{\mathrm{phy}}$ separates across mode pairs $(k,l)$. Off-diagonal blocks ($k\neq l$) start at zero with zero gradient and remain zero throughout physics pretraining. On the diagonal ($k=l$), let $v_k\in\mathbb C^N$ with entries $v_{k,n}=\theta_{kk,n}-\tilde q_k^n$ denote the deviation from the scheme solution. One GD step gives
\[
v_k^{(j+1)}=(I-\etap H_k)\,v_k^{(j)},
\qquad H_k=\lambda_k|c_k|^2\tilde Q_k,
\qquad v_k^{(0)}=\tilde g_k .
\]
Adding back the discretization bias $d_k$,
\[
h_k(\Tp)=d_k+(I-\etap H_k)^{\Tp}\tilde g_k,
\qquad
P_k(\Tp)=\bigl\|d_k+(I-\etap H_k)^{\Tp}\tilde g_k\bigr\|_h^2 .
\]
For $0<\etap<2/\max_k\lambda_{\max}(H_k)$, every eigenvalue of $I-\etap H_k$ lies in $(-1,1)$, so $v_k\to0$ and $P_k(\Tp)\to f_k=\|d_k\|_h^2$.

Because of the cross term between $d_k$ and the optimization error $(I-\etap H_k)^{\Tp}\tilde g_k$, $P_k(\Tp)$ can dip transiently below $f_k$ at finite $\Tp$: for instance, in the Diag linear reference model on 1D diffusion ($K=128$, $D=0.1$, $\lambda_k=k^{-2}$) at mode $k=101$, $P_k(\Tp)$ reaches $4.8\times10^{-4}$ before converging to $f_k=5.2\times10^{-4}$.

\paragraph{Proof of Theorem~\ref{thm:factor}.}
Write the physics pretraining deviation of output mode $k$ from the scheme coefficients $\tilde q_k^nz_k^*$ as $V_k$, with frame-$n$ row $V_{k,n}$. The population physics pretraining loss $\mathcal L_{\mathrm{phy}}$ on output mode $k$ is
\[
\tfrac12\,\Delta t\sum_{n=0}^{N-1}|c_k|^2\,(\tilde D_kV_k)_n\,(U_k^*\Lambda U_k)\,(\tilde D_kV_k)_n^* ,
\]
so one GD step maps
\[
V_k\mapsto V_k-\etap|c_k|^2\,\tilde D_k^*\tilde D_kV_k\,(U_k^*\Lambda U_k).
\]

Because $e_k$ lies in the column span of $U_k$ and $\Lambda$ is diagonal,
\[
(U_k^*\Lambda U_k)\,z_k=U_k^*\Lambda e_k=\lambda_kz_k ,
\]
so $z_k$ is an eigenvector of $U_k^*\Lambda U_k$. Persistence starts at $V_k=\tilde g_kz_k^*$. By induction, $V_k$ retains the rank-one form $v\,z_k^*$, where the temporal profile evolves as $v\mapsto(I-\etap H_k)v$. After $\Tp$ physics pretraining steps, the coefficient error of output mode $k$ relative to the exact operator ($q_k^ne_k^*$, which lies in the span of $U_k$) is therefore $h_{k,n}z_k^*$, with $h_k(\Tp)$ given by Eq.~\eqref{eq:split_error}.

During label fine-tuning on $B$ noiseless solver labels, GD on $\tfrac1{2B}\sum_i|(\vartheta_{k,n}-\vartheta^\star_{k,n})U_k^*\hat a_i|^2$ updates each output frame $n$ via the same input-space contraction:
\[
E_{k,n}\mapsto E_{k,n}\bigl(I-\etal\,U_k^*\widehat\Lambda_BU_k\bigr).
\]
After $\Tl$ label fine-tuning steps, $E_{k,n}=h_{k,n}(\Tp)\,z_k^*M_{k,\Tl}$ with $M_{k,\Tl}=(I-\etal U_k^*\widehat\Lambda_B U_k)^{\Tl}$.

The population test risk of output mode $k$ is therefore
\[
\Delta t\sum_{n=1}^{N}E_{k,n}(U_k^*\Lambda U_k)E_{k,n}^*
=\Bigl(\Delta t\sum_{n=1}^{N}|h_{k,n}(\Tp)|^2\Bigr)\,z_k^*M_{k,\Tl}(U_k^*\Lambda U_k)M_{k,\Tl}^*z_k
=P_k(\Tp)\,L_k(B,\Tl).
\]
Summing over $k=1,\ldots,K$ yields Eq.~\eqref{eq:factor}. For Dense ($U_k=I$), $L_k=e_k^*M_{\Tl}\Lambda M_{\Tl}^*e_k$ with Hermitian $M_{\Tl}=(I-\etal\widehat\Lambda_B)^{\Tl}$; for Diag ($U_k=e_k$), $L_k=\lambda_k(1-\etal\hat\lambda_{B,k})^{2\Tl}$. No assumption on $\widehat\Lambda_B$ is required, and $P_k(\Tp)\to f_k$ follows from the physics pretraining dynamics above.\hfill$\square$

\paragraph{Proof of Corollary~\ref{cor:division}.}
$\widehat\Lambda_B$ is positive semidefinite with range equal to $\operatorname{span}\{\hat a_1,\ldots,\hat a_B\}$. For $0<\etal<2/\lambda_{\max}(\widehat\Lambda_B)$, $M_{\Tl}=(I-\etal\widehat\Lambda_B)^{\Tl}$ converges as $\Tl\to\infty$ to the orthogonal projector $I-\Pi_B$ onto $\ker(\widehat\Lambda_B)$, giving Eq.~\eqref{eq:dense_inf}. When the labeled inputs span the coordinate subspace indexed by the covered band $C$, $(I-\Pi_B)e_k=e_k\mathbf 1\{k\notin C\}$, so $L_k(B,\infty)=\lambda_k\mathbf 1\{k\notin C\}$ and Eq.~\eqref{eq:factor} reduces to Eq.~\eqref{eq:division}; taking $\Tp\to\infty$ gives $\sum_{k\notin C}\lambda_kf_k$.\hfill$\square$

\paragraph{Coarse labels.}
Theorem~\ref{thm:factor} and Cor.~\ref{cor:division} supervise every output mode and restrict coverage through the labeled inputs. Coarse labels (Sec.~\ref{sec:exp_setup}) instead keep inputs unfiltered and supervise only the output modes $k\le m$, so we state the factorization for this loss separately.

\begin{proposition}[Coarse labels]
\label{prop:coarse}
In a subspace linear reference model initialized at persistence, replace $\mathcal L_{\mathrm{label}}$ by the band-restricted loss
\[
\mathcal L_{\mathrm{label}}^{(m)}(\theta)
=\frac{1}{2B}\sum_{i=1}^{B}\bigl\|\mathcal P_m\bigl(u_\theta(a_i)-u_{\mathrm{ref}}(a_i)\bigr)\bigr\|_h^2 ,
\]
where $\mathcal P_m$ retains the Fourier modes $k\le m$ of every output frame. With $P_k$ and $L_k$ as in Thm.~\ref{thm:factor}, for all $\Tp$, $B$, and $\Tl$,
\begin{equation}
\R_h(\Tp,B,\Tl)
=\sum_{k\le m}P_k(\Tp)L_k(B,\Tl)+\sum_{k>m}\lambda_kP_k(\Tp).
\label{eq:coarse_factor}
\end{equation}
If label fine-tuning GD converges and $z_k\in\operatorname{span}\{U_k^*\hat a_i\}_{i=1}^B$ for every $k\le m$, then $\R_h(\Tp,B,\infty)=\sum_{k>m}\lambda_kP_k(\Tp)$, which is Eq.~\eqref{eq:division} with covered band $C=\{k\le m\}$.
\end{proposition}

\emph{Proof.} By Parseval's identity, $\mathcal L_{\mathrm{label}}^{(m)}$ is the sum over $k\le m$ of the per-mode label losses in the proof of Thm.~\ref{thm:factor}, and it does not depend on the coefficients of any output mode $k>m$. Each mode $k>m$ therefore keeps its pretrained coefficient error $h_{k,n}(\Tp)z_k^*$ and, since $(U_k^*\Lambda U_k)z_k=\lambda_kz_k$, contributes $\lambda_kP_k(\Tp)$ to the test risk. Each mode $k\le m$ follows the label fine-tuning update of Thm.~\ref{thm:factor} and contributes $P_k(\Tp)L_k(B,\Tl)$. For $0<\etal<2/\lambda_{\max}(U_k^*\widehat\Lambda_BU_k)$, $M_{k,\Tl}$ converges to the orthogonal projector onto $\ker(U_k^*\widehat\Lambda_BU_k)$, which annihilates $z_k$ if and only if $z_k$ lies in the range $\operatorname{span}\{U_k^*\hat a_i\}_{i=1}^B$; in that case $L_k(B,\infty)=0$ for $k\le m$.\hfill$\square$

In the Diag model the condition reads $\hat\lambda_{B,k}>0$: once the labeled inputs excite every mode $k\le m$, coarse labels give the same risk as cutoff labels with $C=\{k\le m\}$. In the Dense model the condition requires $e_k\in\operatorname{span}\{\hat a_i\}_{i=1}^B$, which generic unfiltered inputs satisfy only for $B\ge K$; for smaller $B$, each mode $k\le m$ retains the factor $L_k(B,\infty)$ of Eq.~\eqref{eq:dense_inf}. Coarse and cutoff labels therefore coincide only for models that identify each retained mode from the labeled inputs; Fig.~\ref{fig:soft_cutoff}c checks this correspondence for an FNO.

Pointwise supervision on $N_c$ equispaced grid points is a different loss. On these points $e^{ikx}$ and $e^{ik'x}$ coincide whenever $k\equiv k'\pmod{N_c}$, so the pointwise loss measures aliased sums of error coefficients and couples output modes below and above $N_c/2$. Proposition~\ref{prop:coarse} does not cover this loss.

\begin{corollary}[Size and location of the discretization floor]
\label{cor:ceiling}
For 1D diffusion under CN, let $x_k=Dk^2\Delta t$ and $\tau=N\Delta t$. If $x_k\ll1\ll Dk^2\tau$, then $f_k\simeq\Delta t\,x_k^3/576=D^3\Delta t^4k^6/576$, and under $\lambda_k=k^{-2\alpha}$ the weighted discretization floor $\lambda_kf_k$ scales as $k^{6-2\alpha}$. More generally, for a stable order-$\ell$ scheme on fixed time-resolved (non-stiff) modes, $f_k=O(\Delta t^{2\ell})$; if $|\sigma_k|\asymp k^{j}$, reducing $\Delta t$ by a factor $r$ shifts the stiff onset ($|\sigma_k|\Delta t\asymp1$) to $r^{1/j}$ times higher wavenumbers.
\end{corollary}
\begin{proof}
Write $a_k=Dk^2$. For $x_k\ll1$,
\[
\log\frac{1-x_k/2}{1+x_k/2}=-x_k-\frac{x_k^3}{12}+O(x_k^5),
\]
so $\tilde q_k^n=q_k^n\exp\bigl(-n x_k^3/12+O(nx_k^5)\bigr)$ and, with $t_n=n\Delta t$,
\[
d_{k,n}=\tilde q_k^n-q_k^n\simeq-\tfrac1{12}\,a_k^3\Delta t^2\,t_n\,e^{-a_kt_n}.
\]
The sum $\Delta t\sum_{n=1}^{N}|d_{k,n}|^2$ is a Riemann sum; for $a_k\tau\gg1$, extending the integral to $[0,\infty)$ gives
\[
f_k\simeq\frac{a_k^6\Delta t^4}{144}\int_0^\infty t^2e^{-2a_kt}\,dt
=\frac{a_k^6\Delta t^4}{144}\cdot\frac1{4a_k^3}
=\frac{a_k^3\Delta t^4}{576}
=\frac{\Delta t\,x_k^3}{576}.
\]
For a stable order-$\ell$ scheme, pointwise trajectory error on a time-resolved mode is $O(\Delta t^\ell)$; squaring and summing over a fixed horizon $\tau$ yields $f_k=O(\Delta t^{2\ell})$. The shift of the stiff onset follows directly from $k^{j}\Delta t\asymp1$.
\end{proof}
Under CN, stiff modes ($x_k\gg1$) have $\tilde q_k\to-1$ and retain undamped sign oscillations, which places the CN floor at high wavenumbers (Sec.~\ref{sec:exp_floor}). On stiff modes ($|\sigma_k|\Delta t\gtrsim1$), we evaluate $f_k$ from the exact stability function $R$, as used in Fig.~\ref{fig:mech}a,b.

\begin{corollary}[Optimizer invariance of the discretization floor]
\label{cor:optinv}
Let $A_k\succ0$ and consider preconditioned physics pretraining $v_k^{(j+1)}=(I-\etap A_kH_k)v_k^{(j)}$. If $0<\etap<2/\lambda_{\max}(A_k^{1/2}H_kA_k^{1/2})$ for every $k$, then $v_k\to0$ and $P_k\to f_k$. For $A_k=H_k^{-1}$, every mode contracts uniformly by $1-\etap$. Any positive per-mode reweighting of the physics residual likewise preserves the converged floor $f_k$.
\end{corollary}
\begin{proof}
The matrix $A_kH_k$ is similar to the symmetric positive definite matrix $A_k^{1/2}H_kA_k^{1/2}$:
\[
A_kH_k=A_k^{1/2}\bigl(A_k^{1/2}H_kA_k^{1/2}\bigr)A_k^{-1/2}.
\]
Its eigenvalues are therefore real and positive, and the step-size condition places every eigenvalue of $I-\etap A_kH_k$ in $(-1,1)$. Hence $v_k\to0$ regardless of $A_k$, and for $A_k=H_k^{-1}$ the iteration matrix reduces to $(1-\etap)I$.
\end{proof}
Curvature-aware preconditioning shortens the optimization transient~\cite{khodakarami2026spectral}, but the converged limit remains the scheme solution $u_h$ and its discretization floor.

\emph{Preconditioning compresses the exchange.} For $N=1$ and a scalar per-mode preconditioner $A_k=a_k>0$, the physics pretraining decay rates become $\nu_k=-\log(1-\etap a_k\omega_k)$, while $w_k$ and both stage limits remain unchanged. If $a_k\propto\omega_k^{-\chi}$ with $0\le\chi\le1$, then $\nu_k\propto k^{(1-\chi)\gamma}$ in the small-step regime, and Thm.~\ref{thm:exchange} holds with $\gamma$ replaced by $(1-\chi)\gamma$: doubling label coverage $m$ multiplies the physics pretraining budget by $2^{-(1-\chi)\gamma}$. Plain GD corresponds to $\chi=0$, whereas the ideal preconditioner $A_k=H_k^{-1}$ corresponds to $\chi=1$, equalizing all per-mode decay rates and making the physics pretraining budget independent of label coverage. Because Adam normalizes parameter updates by running root-mean-square gradients, it acts as a partial preconditioner: while its effective $\chi$ depends on model parameterization, this mechanism explains why Adam preserves the predicted scaling direction in most settings while compressing budget ratios toward one (Fig.~\ref{fig:exgrid}; per-mode rate fits in App.~\ref{app:exchange}). Finally, because plain GD requires $\etap<2/\max_k\omega_k$, absolute step counts grow with the maximum grid curvature (and thus with grid resolution), whereas budget ratios across label counts cancel this global factor.

\paragraph{Kernel interpolation.}
We next express error erasure through the tangent kernel, which covers the Dense and Diag models in one formula and prepares the analysis of deep operator models. Linearize the operator around the physics-pretrained checkpoint $\theta_0$ as $u_\theta(a)=u_{\theta_0}(a)+J(a)(\theta-\theta_0)$ (which holds with equality in linear reference models), let $e_0(a)=u_{\theta_0}(a)-u_{\mathrm{ref}}(a)$ be the pretrained error, and let $\mathcal K(a,a')=J(a)J(a')^*$ denote the tangent kernel.
\begin{proposition}[Label fine-tuning removes the kernel interpolant]
\label{prop:kernel}
Label fine-tuning GD on $B$ noiseless solver labels $A_B=\{a_1,\dots,a_B\}$ with stable step size $0<\etal<2B/\sigma_{\max}(J_B)^2$ converges, leaving for every input $a$ the asymptotic error
\begin{equation}
e_\infty(a)=e_0(a)-\mathcal K(a,A_B)\,\mathcal K(A_B,A_B)^{+}\,e_0(A_B).
\label{eq:kernel_interp}
\end{equation}
With a fixed preconditioner $\Sigma\succ0$, Eq.~\eqref{eq:kernel_interp} holds with $\mathcal K(a,a')=J(a)\Sigma J(a')^*$. Specializing to the Diag and Dense linear reference models recovers Eqs.~\eqref{eq:diag_inf} and~\eqref{eq:dense_inf}.
\end{proposition}
\emph{Proof.} Stack the labeled Jacobians and errors as $J_B=[J(a_1);\dots;J(a_B)]$ and $e_0(A_B)$. Writing $\delta\theta=\theta-\theta_0$, the linearized label fine-tuning loss $\mathcal L_{\mathrm{label}}$ is
\[
\tfrac1{2B}\bigl\|e_0(A_B)+J_B\,\delta\theta\bigr\|^2 .
\]
Because every gradient lies in $\operatorname{range}(J_B^*)$, GD initialized at $\delta\theta=0$ with $0<\etal<2B/\sigma_{\max}(J_B)^2$ remains in $\operatorname{range}(J_B^*)$ and converges to the minimum-norm least-squares solution
\[
\delta\theta^\star=-J_B^{+}e_0(A_B)=-J_B^*(J_BJ_B^*)^{+}e_0(A_B).
\]
Substituting $\delta\theta^\star$ yields
\[
e_\infty(a)=e_0(a)+J(a)\,\delta\theta^\star=e_0(a)-J(a)J_B^*(J_BJ_B^*)^{+}e_0(A_B),
\]
which is Eq.~\eqref{eq:kernel_interp} with $\mathcal K(a,A_B)=J(a)J_B^*$ and $\mathcal K(A_B,A_B)=J_BJ_B^*$.

For a fixed preconditioner $\Sigma\succ0$, set $\delta\theta=\Sigma^{1/2}\phi$: plain GD in $\phi$ is $\Sigma$-preconditioned GD in $\delta\theta$ with Jacobian $J\Sigma^{1/2}$ and kernel $J\Sigma J^*$.\hfill$\square$

\emph{Diag.} Each parameter $\vartheta_{k,n}$ acts on a single mode $k$, so $J(a)$ scales mode $k$ by $\hat a_k$ and $\mathcal K(a,a')=\mathrm{diag}_k(\hat a_k\overline{\hat a'_k})$ at every output frame. After converged physics pretraining, mode $k$ carries error $e_{0,k}(a)=d_k\hat a_k$; kernel interpolation from $A_B$ recovers $e_{0,k}$ exactly whenever some $\hat a_{i,k}\neq0$ and vanishes otherwise, recovering Eq.~\eqref{eq:diag_inf}.

\emph{Dense.} Every output mode reads the full input vector, giving $\mathcal K(a,a')=\langle\hat a,\hat a'\rangle I$. With $e_0(a)=\operatorname{diag}(d_k)\hat a$, the kernel interpolant is $\operatorname{diag}(d_k)\Pi_B\hat a$, leaving $e_\infty(a)=\operatorname{diag}(d_k)(I-\Pi_B)\hat a$ and population risk $\sum_kf_kL_k(B,\infty)$ as in Eq.~\eqref{eq:dense_inf}. When $A_B$ spans a coordinate band $C$, $\Pi_B$ is the coordinate projector onto $C$, and both Diag and Dense reduce to $\sum_{k\notin C}\lambda_kf_k$.

At finite $\Tl$, Thm.~\ref{thm:factor} gives $\R^{\mathrm{Diag}}_h(\infty,B,\Tl)=\sum_k\lambda_kf_k|1-\etal\hat\lambda_{B,k}|^{2\Tl}$: the tangent kernel governs mode identifiability while $\hat\lambda_{B,k}$ sets the convergence rate.

Unlike coordinate cutoffs, an oblique Dense projection $I-\Pi_B$ need not contract every mode under $\Lambda$: for $\Lambda=\mathrm{diag}(1,\tfrac14)$ and $I-\Pi_B=\tfrac12\bigl(\begin{smallmatrix}1&1\\1&1\end{smallmatrix}\bigr)$, $e_2^*\Lambda e_2=\tfrac14$ whereas $e_2^*(I-\Pi_B)\Lambda(I-\Pi_B)e_2=\tfrac5{16}$. Coordinate cutoffs commute with $\Lambda$ and never raise converged risk.

\emph{The two linear reference models as kernel extremes.} Once physics pretraining converges ($e_0=u_h-u_{\mathrm{ref}}$), label fine-tuning removes precisely the component of the discretization floor interpolable by $\mathcal K$ from the solver labels. The Diag kernel is diagonal in frequency: a single noiseless solver label exciting all modes provides one independent equation per mode and identifies the full operator at $\Tl\to\infty$, whereas solver labels whose covered band misses the discretization floor leave it untouched at any label count $B$. Conversely, the Dense kernel is the global input inner product: each solver label probes one input direction, so label fine-tuning erases the discretization floor only as the labeled inputs span the subspace carrying it. An FNO combines per-mode spectral weights with shared spatial layers, introducing off-diagonal cross-frequency blocks into $\mathcal K$ that can either reduce or amplify uncovered error during label fine-tuning; freezing shared layers in a linear FNO recovers the decoupled Diag kernel exactly.

Linearizing Burgers around a background state $\bar u$ gives symbol $\tilde\sigma_k=-i\bar u\kappa_k-\nu\kappa_k^2$ ($\kappa_k=2\pi k$); for $|\bar u|\approx1$ and $\Delta t=0.01$, the stiff onset $|\bar u|\kappa_k\Delta t\approx1$ occurs near $k=16$, matching App.~\ref{app:floor}.

\paragraph{Transfer identity.}
In deep operator models such as FNOs~\cite{li2021fno}, shared layers and nonlinearities can couple frequencies during label fine-tuning. Let $e=(e_C,e_U)$ stack the real Fourier coefficients of the prediction error $u_\theta-u_{\mathrm{ref}}$ on the covered ($C$) and uncovered ($U$) bands. Linearizing around the physics-pretrained parameters $\theta_0$ gives $e\approx e(0)+J(\theta-\theta_0)$, where $e(0)$ and $J$ are the error and Jacobian at $\theta_0$, with tangent kernel $\mathcal K=JJ^\top$. When $\mathcal L_{\mathrm{label}}$ supervises only $e_C$ and $\mathcal K_{CC}\succ0$, $\Tl$ label fine-tuning GD steps yield
\begin{equation}
e_U(\Tl)-e_U(0)
=
\mathcal K_{UC}\mathcal K_{CC}^{-1}
\bigl(e_C(\Tl)-e_C(0)\bigr),
\label{eq:transfer}
\end{equation}
where $e_C(\Tl)$ and $e_U(\Tl)$ denote the two blocks after $\Tl$ steps. Thus $\mathcal K_{UC}=0$ leaves uncovered error unchanged, whereas $\mathcal K_{UC}\neq0$ can reduce or amplify it (App.~\ref{app:channels}).
\begin{proposition}[Transfer identity]
\label{prop:transfer}
In the linearized setting of Eq.~\eqref{eq:transfer}, if $\mathcal K_{CC}\succ0$, then $\Tl$ label fine-tuning GD steps on $\mathcal L_{\mathrm{label}}$ with any $\etal>0$ satisfy Eq.~\eqref{eq:transfer}. Moreover, the uncovered error $e_U$ remains unchanged for every initial error $e(0)$ and every $\Tl\ge1$ if and only if $\mathcal K_{UC}=0$.
\end{proposition}
As $e_C(\Tl)\to0$, Eq.~\eqref{eq:transfer} recovers the block form of Eq.~\eqref{eq:kernel_interp}. Under preconditioning by $\Sigma\succ0$, replacing $\mathcal K$ with $J\Sigma J^\top$ shows that the optimizer also shapes cross-frequency transfer (Cor.~\ref{cor:precond}), while shared lifting, pointwise, and projection layers render $\mathcal K_{UC}\neq0$.
\emph{Proof.} Writing the quadratic label fine-tuning loss on the covered block as $\frac12 e_C^\top S_C e_C$ with $S_C\succ0$, its gradient is $J_C^\top S_Ce_C$, so one GD step updates the two blocks by
\[
\Delta e_C=-\etal\,\mathcal K_{CC}S_Ce_C,
\qquad
\Delta e_U=-\etal\,\mathcal K_{UC}S_Ce_C .
\]
Eliminating $S_Ce_C$ via $\mathcal K_{CC}\succ0$ gives
\[
\Delta e_U=\mathcal K_{UC}\mathcal K_{CC}^{-1}\,\Delta e_C .
\]
Because the matrix $\mathcal K_{UC}\mathcal K_{CC}^{-1}$ is constant across steps, summing over $\Tl$ steps yields Eq.~\eqref{eq:transfer} for any $\etal>0$.

If $\mathcal K_{UC}=0$, then $\Delta e_U=0$ at every step. Conversely, if $e_U(\Tl)=e_U(0)$ for every initial error $e(0)$, setting $\Tl=1$ forces $\mathcal K_{UC}S_Ce_C(0)=0$ for all $e_C(0)$; since $S_C$ is invertible, $\mathcal K_{UC}=0$.\hfill$\square$

\begin{corollary}[Preconditioned transfer]
\label{cor:precond}
For preconditioned updates $\delta\theta_{j+1}=\delta\theta_j-\etal\Sigma J_C^\top S_Ce_C(j)$ with fixed $\Sigma\succ0$, Prop.~\ref{prop:transfer} holds with $\mathcal K^\Sigma=J\Sigma J^\top$ whenever $\mathcal K^\Sigma_{CC}\succ0$. For step-varying $\Sigma_j$, $e_U$ remains unchanged whenever $J_U\Sigma_jJ_C^\top=0$ at every step $j$; disjoint per-mode parameter blocks with block-preserving updates (including diagonal Adam on mode-separated spectral weights) satisfy this condition.
\end{corollary}
\begin{proof}
For fixed $\Sigma\succ0$, $\Delta e=-\etal J\Sigma J_C^\top S_Ce_C$, so the proof of Prop.~\ref{prop:transfer} applies with $JJ^\top$ replaced by $J\Sigma J^\top$. For step-varying $\Sigma_j$,
\[
\Delta e_U(j)=-\etal\,J_U\Sigma_jJ_C^\top S_Ce_C(j) ,
\]
which vanishes at every step when $J_U\Sigma_jJ_C^\top=0$.
\end{proof}

\paragraph{Proof of Theorem~\ref{thm:exchange}.}
For $N=1$, Eq.~\eqref{eq:split_error} gives
\[
h_k(\Tp)=d_k+\rho_k^{\Tp}\tilde g_k,\qquad \rho_k=1-\etap\omega_k .
\]
Under converged Dense label fine-tuning on $\{1,\ldots,m\}$, Thm.~\ref{thm:factor} and Cor.~\ref{cor:division} yield $L_k(B,\infty)=\lambda_k\mathbf 1\{k>m\}$. Setting $d_k=0$ on $k>m$ and extending $\Tp$ to continuous $t\ge0$ gives
\[
\R(t,m)=\Delta t\sum_{k>m}w_k\,\rho_k^{2t}=\Delta t\sum_{k>m}w_k\,e^{-2\nu_kt},
\]
and dividing by $\R(0,m)=\Delta t\sum_{k>m}w_k$ yields Eq.~\eqref{eq:exchange}. Because $0<\rho_k<1$, $\R(t,m)/\R(0,m)$ is continuous and strictly decreasing from $1$ to $0$, ensuring a unique crossing $t_\varepsilon(m)$ and $\Tpe{\varepsilon}(m)=\lceil t_\varepsilon(m)\rceil$.

We present the limit for exact power laws $w_k=C_w k^{-\beta}$ and $\nu_k=\nu_{m+1}(k/(m+1))^{\gamma}$; under $w_k/(C_wk^{-\beta})\to1$ and $\nu_k/(C_\nu k^{\gamma})\to1$ uniformly on $k>m$ as $m\to\infty$, each summand below is perturbed by $1+o(1)$ in weight and exponent while remaining dominated by $s^{-\beta}$, yielding the same limit. Setting $s_k=k/(m+1)$ and $x=2\nu_{m+1}t$, Eq.~\eqref{eq:exchange} becomes
\[
G_m(x)=\frac{\sum_{m<k\le K}s_k^{-\beta}\,e^{-x s_k^{\gamma}}}{\sum_{m<k\le K}s_k^{-\beta}} .
\]

Multiplying numerator and denominator by $1/(m+1)$ turns both into Riemann sums of mesh $1/(m+1)$ over $s\in[1,K/(m+1)]$:
\[
\frac1{m+1}\sum_{m<k\le K}s_k^{-\beta}e^{-xs_k^{\gamma}}\to\int_1^{\infty}s^{-\beta}e^{-xs^{\gamma}}\,ds,
\qquad
\frac1{m+1}\sum_{m<k\le K}s_k^{-\beta}\to\int_1^{\infty}s^{-\beta}\,ds=\frac1{\beta-1},
\]
since both integrands are bounded by the integrable $s^{-\beta}$ ($\beta>1$) and the tail beyond $K/m$ carries weight fraction $(m/K)^{\beta-1}\to0$. Hence, for each $x\ge0$,
\[
G_m(x)\to F_{\beta,\gamma}(x)=(\beta-1)\int_1^\infty s^{-\beta}e^{-xs^{\gamma}}\,ds .
\]
Because each $G_m$ is monotone nonincreasing in $x$ and $F_{\beta,\gamma}$ is continuous, convergence is uniform on compact subsets of $[0,\infty)$, establishing Eq.~\eqref{eq:scaling} (and showing $\R(0,m)\,m^{\beta-1}\to C_w\Delta t/(\beta-1)$).

For Eq.~\eqref{eq:exchange_simple}, $F_{\beta,\gamma}$ is continuous and strictly decreasing from $1$ to $0$ for all $\gamma\in\mathbb R$, so $F_{\beta,\gamma}(x_\varepsilon)=\varepsilon$ admits a unique root $x_\varepsilon>0$. For any $\delta\in(0,x_\varepsilon)$, $F_{\beta,\gamma}(x_\varepsilon-\delta)>\varepsilon>F_{\beta,\gamma}(x_\varepsilon+\delta)$, so $G_m(x_\varepsilon-\delta)>\varepsilon>G_m(x_\varepsilon+\delta)$ for all sufficiently large $m$. Monotonicity of $G_m$ places $2\nu_{m+1}t_\varepsilon(m)$ in $(x_\varepsilon-\delta,x_\varepsilon+\delta)$, proving $2\nu_{m+1}t_\varepsilon(m)\to x_\varepsilon$ for every $\varepsilon\in(0,1)$.\hfill$\square$

\paragraph{Budget ratios, fixed-risk budget, and Corollary~\ref{cor:square}.}
Evaluating Eq.~\eqref{eq:exchange_simple} at coverages $m_1<m_2$ and dividing gives
\[
\frac{t_\varepsilon(m_2)}{t_\varepsilon(m_1)}
=\frac{\nu_{m_1+1}}{\nu_{m_2+1}}\,(1+o(1))
=\Bigl(\frac{m_2+1}{m_1+1}\Bigr)^{-\gamma}(1+o(1))
\to\Bigl(\frac{m_2}{m_1}\Bigr)^{-\gamma},
\]
which proves Eq.~\eqref{eq:multiple}. For a fixed absolute risk target, $\R(t,m)=\sum_{k>m}\lambda_kP_k(t)$ is a sum of nonnegative terms, so at every $t$ it is nonincreasing in $m$, as is the first $t$ reaching any fixed threshold (requiring neither power laws nor vanishing discretization bias). For its asymptotic form as $m,m^\star\to\infty$ at fixed coverage ratio $\varrho=m/m^\star\in(0,1)$, write $R_0(m)=\sum_{k>m}w_k$: since $R_0(m)m^{\beta-1}$ converges, matching the label-only risk $R_0(m^\star)$ from coverage $m$ corresponds to relative target $R_0(m^\star)/R_0(m)\to\varrho^{\beta-1}$. Uniform convergence $G_m\to F_{\beta,\gamma}$ implies $2\nu_{m+1}t_{\mathrm{abs}}\to F_{\beta,\gamma}^{-1}(\varrho^{\beta-1})$ (Eq.~\eqref{eq:exchange_simple} with $\varepsilon=\varrho^{\beta-1}$); using $\nu_{m+1}/\nu_{m^\star+1}\to\varrho^{\gamma}$ yields $t_{\mathrm{abs}}=\Phi(\varrho)/(2\nu_{m^\star+1})\,(1+o(1))$ with $\Phi(\varrho)=\varrho^{-\gamma}F_{\beta,\gamma}^{-1}(\varrho^{\beta-1})$. Finally, for Cor.~\ref{cor:square}, implicit Euler on an operator of spatial order $2p$ has $c_k=1+Dk^{2p}\Delta t$ and $\tilde q_k=1/c_k$; on stiff modes ($Dk^{2p}\Delta t\gg1$), $\tilde q_k\to0$ gives $w_k=\lambda_k|1-\tilde q_k|^2\sim\lambda_k\propto k^{-2\alpha}$ ($\beta=2\alpha$) and $\omega_k=\lambda_k|c_k|^2/\Delta t^2\propto k^{4p-2\alpha}$ ($\gamma=4p-2\alpha$). Under 1D cutoff labels ($m=B/2$), doubling $B$ doubles $m$ and multiplies the physics pretraining budget by $2^{-\gamma}$.\hfill$\square$

\emph{Remarks.} The root $x_\varepsilon$ depends only on $(\beta,\gamma,\varepsilon)$, not on $B$ or $m$. When $\gamma>0$, mode $m+1$ is the slowest uncovered mode and $x_\varepsilon<\ln(1/\varepsilon)$; when $\gamma=0$, $x_\varepsilon=\ln(1/\varepsilon)$; when $\gamma<0$, mode $m+1$ is the fastest uncovered mode, the slower high-frequency tail governs crossing, and $x_\varepsilon>\ln(1/\varepsilon)$.

For large $x$, $F_{\beta,\gamma}(x)\simeq(\beta-1)e^{-x}/(\gamma x)$ when $\gamma>0$, $F_{\beta,0}(x)=e^{-x}$ when $\gamma=0$, and (substituting $u=xs^{-|\gamma|}$) $F_{\beta,\gamma}(x)\simeq\Gamma(1+r)\,x^{-r}$ with $r=(\beta-1)/|\gamma|$ when $\gamma<0$, giving $x_\varepsilon\simeq(\Gamma(1+r)/\varepsilon)^{1/r}$ as $\varepsilon\to0$.

\emph{Worth of a solver label at fixed risk.} The rescaled fixed-risk budget curve $\Phi(\varrho)=\varrho^{-\gamma}F_{\beta,\gamma}^{-1}(\varrho^{\beta-1})$ for $\varrho=m/m^\star\in(0,1)$ has three explicit limits. For $\gamma=0$, $\Phi(\varrho)=(\beta-1)\ln(1/\varrho)$. For $\gamma<0$, the algebraic tail above gives $\Phi(\varrho)\to\Gamma(1+r)^{1/r}$ as $\varrho\to0$: physics-only steps to reach $R_0(m^\star)$ are already finite on this scale, so the first few solver labels save almost no steps. For $\gamma<\beta-1$, $F_{\beta,\gamma}(x)=1-x(\beta-1)/(\beta-1-\gamma)+o(x)$, giving $\Phi(\varrho)\simeq(\beta-1-\gamma)(1-\varrho)$ as $\varrho\to1$. Direct evaluation with $K=2^{18}$ modes for diffusion ($\beta=2\alpha$, $\gamma=4-2\alpha$, $\alpha\in\{1,1.5,2,2.5,3\}$) agrees with $\Phi(\varrho)$ within $1.2\%$ at $m^\star=512$ across $\varrho\in\{1/4,1/2,3/4\}$, and the curves at $m^\star=128$ and $512$ agree within $2.4\%$. At $\varrho=1/4,1/2,3/4$, exact values of $2\nu_{m^\star+1}t_{\mathrm{abs}}$ are $6.50,0.49,0.043$ ($\alpha=1$); $4.15,2.08,0.86$ ($\alpha=2$); and $2.20,1.87,1.11$ ($\alpha=2.5$, reaching $2.211$ at $\varrho=1/16$ vs.\ the $\varrho\to0$ limit $2.213$). With unit costs $c_\ell$ per solver label and $c_p$ per physics pretraining step, total compute along the iso-risk curve is $2c_\ell m^\star\varrho+c_p\Phi(\varrho)/(2\nu_{m^\star+1})$, with interior stationary point $-\Phi'(\varrho)=4c_\ell m^\star\nu_{m^\star+1}/c_p$. Numerically over $\varrho=1/8,\dots,7/8$, $\Phi$ is convex for $\gamma\ge0$ and concave for $\gamma<0$: thus $\gamma\ge0$ favors an interior mix of solver labels and physics pretraining that shifts smoothly with $c_\ell/c_p$, whereas $\gamma<0$ favors an endpoint (pure solver labels or nearly pure physics pretraining).

\emph{Finite-coverage bound.} Whenever $\nu_k$ is nondecreasing on $k>m$, every uncovered mode decays at least as fast as $\nu_{m+1}$, so $\R(t,m)/\R(0,m)\le e^{-2\nu_{m+1}t}$ and $t_\varepsilon(m)\le\ln(1/\varepsilon)/(2\nu_{m+1})$ at every finite $m$.

\emph{Other operators and residuals.} A stiff operator of order $2p$ ($|c_k|\propto k^{2p}$) yields $\gamma=4p-2\alpha$, whereas a physics residual with flat spectral weighting ($|c_k|=1$, as in the matched residual) yields $\gamma=-2\alpha$. In both cases, $\Tpe{\varepsilon}(m)$ measures steps to achieve a relative factor $\varepsilon$ over the label-only risk $\R(0,m)$, which itself shrinks with $m$: solver labels do not alter physics pretraining curvature, but shift which modes remain in the uncovered band. Under rough inputs (small $\alpha$), label fine-tuning removes slowly pretrained low modes and lowers the budget; under smooth inputs (large $\alpha$), label fine-tuning removes rapidly pretrained low modes and raises the budget.

\emph{Higher dimensions.} In $d$ spatial dimensions with isotropic $w_k$ and $\nu_k$ depending on $|k|$, shells of radius $s$ contain $\propto s^{d-1}$ modes, yielding $F_{\beta-d+1,\gamma}$ for $\beta>d$. Since $B$ cutoff labels cover radius $m\propto B^{1/d}$, doubling $B$ multiplies the physics pretraining budget by $2^{-\gamma/d}$. When $\beta\le d$, the uncovered sum $\sum_{|k|>m}|k|^{-\beta}$ is dominated by the grid cutoff $K$ and the asymptotic law breaks down: on a 2D lattice for diffusion under implicit Euler, the fitted slope of $\log\Tpe{\varepsilon}$ vs.\ $\log m$ is $-0.96$ at $\alpha=1.5$ and $+1.06$ at $\alpha=2.5$ (predicted: $-1$ and $+1$ at cutoff radius $256$), but $-1.61$ and $-1.68$ at the borderline $\alpha=1$ ($\beta=2=d$) for cutoff radii $64$ and $256$ (naively $-2$). In 1D, the borderline is $\alpha=1/2$.

\emph{Nonzero discretization bias.} On the uncovered band, define $\|v\|^2=\sum_{k>m}\lambda_k|v_k|^2$ and let $\phi=\|d\|^2/\R(0,m)$ denote the uncovered discretization-bias share (up to the common factor $\Delta t$, $\R(\Tp,m)^{1/2}=\|d+\rho^{\Tp}\tilde g\|$ and $\R(0,m)^{1/2}=\|d+\tilde g\|$). By the triangle inequality,
\[
\bigl|\R(\Tp,m)^{1/2}-\|\rho^{\Tp}\tilde g\|\bigr|\le\|d\|,
\qquad
(1-\sqrt\phi)\,\R(0,m)^{1/2}\le\|\tilde g\|\le(1+\sqrt\phi)\,\R(0,m)^{1/2}.
\]
Writing $r(\Tp)=\|\rho^{\Tp}\tilde g\|^2/\|\tilde g\|^2$ for the zero-bias ratio in Eq.~\eqref{eq:exchange} and assuming $\phi<\varepsilon$:
\begin{itemize}
\item If $r(\Tp)\le\varepsilon_-:=\bigl((\sqrt\varepsilon-\sqrt\phi)/(1+\sqrt\phi)\bigr)^2$, then $\R(\Tp,m)^{1/2}\le\|\rho^{\Tp}\tilde g\|+\|d\|\le\sqrt\varepsilon\,\R(0,m)^{1/2}$, so the target is reached.
\item Conversely, if $\R(\Tp,m)\le\varepsilon\R(0,m)$, then $\|\rho^{\Tp}\tilde g\|\le\R(\Tp,m)^{1/2}+\|d\|\le(\sqrt\varepsilon+\sqrt\phi)\R(0,m)^{1/2}$, implying $r(\Tp)\le\varepsilon_+:=\bigl((\sqrt\varepsilon+\sqrt\phi)/(1-\sqrt\phi)\bigr)^2$.
\end{itemize}
Thus $\Tpe{\varepsilon}$ is sandwiched between the zero-bias budgets at $\varepsilon_+$ and $\varepsilon_-$. On our 1D and 2D APEBench diffusion grids, the implicit-Euler discretization-floor share satisfies $\phi\le0.002$ across all $B$, bracketing $\varepsilon=0.25$ tightly within $[0.19,0.33]$. By contrast, on dispersion under implicit-Euler or CN residuals, $\phi\in[0.21,0.80]$ approaches or exceeds $\varepsilon=0.25$, rendering the bound vacuous. Direct evaluation of the finite-grid law with and without $d_k$ confirms both regimes: when $\phi/\varepsilon<0.1$, discretization bias perturbs $\Tpe{\varepsilon}$ by at most $13\%$, whereas on dispersion with CN or implicit-Euler residuals the target is unreached at $B=64$.

\emph{Numerical check.} Section~\ref{sec:exp_exchange} (Fig.~\ref{fig:exchange_main}a; App.~\ref{app:controls_setting}) verifies Eq.~\eqref{eq:exchange} and convergence to $F_{\beta,\gamma}$. At $\alpha=2.5$, expanding label coverage from $m=4$ to $128$ raises the relative-target budget ($\varepsilon=0.25$) from $31$ to $921$ steps, whereas the fixed-risk budget to reach $10^{-3}\R(0,4)$ (below which label-only training falls from $m=32$ on) drops monotonically from $222$ steps to $0$, decreasing with $m$ across all three input spectra.

\paragraph{Several output frames.}
Theorem~\ref{thm:exchange} treats a single output frame ($N=1$); for $N>1$, decay rates at wavenumber $k$ are governed by the eigenvalues of $H_k$.
\begin{proposition}[Multi-frame exchange]
\label{prop:multiframe}
Under the assumptions of Eq.~\eqref{eq:exchange} with $N\ge1$ output frames, let $H_kv_{kj}=\xi_{kj}v_{kj}$ for $j=1,\ldots,N$ be an orthonormal eigendecomposition of $H_k$, expand $\tilde g_k=\sum_jb_{kj}v_{kj}$, set $\nu_{kj}=-\log(1-\etap\xi_{kj})$, and assume $0<\etap\xi_{kj}<1$.
\begin{enumerate}
\item[(a)] The normalized risk satisfies
\[
\frac{\R(\Tp,m)}{\R(0,m)}=\frac{\sum_{k>m}\sum_j\lambda_k|b_{kj}|^2e^{-2\nu_{kj}\Tp}}{\sum_{k>m}\sum_j\lambda_k|b_{kj}|^2}.
\]
\item[(b)] If in addition the scheme is stable ($|\tilde q_k|\le1$) and $\etap\omega_k(1+|\tilde q_k|)^2<1$ on $k>m$, then $\omega_k(1-|\tilde q_k|)^2\le\xi_{kj}\le\omega_k(1+|\tilde q_k|)^2$. Writing $\bar w_k=\lambda_k\|\tilde g_k\|^2$ and $\nu^\pm_k=-\log\bigl(1-\etap\omega_k(1\pm|\tilde q_k|)^2\bigr)$, $\R(\Tp,m)/\R(0,m)$ lies between
\[
\frac{\sum_{k>m}\bar w_ke^{-2\nu^+_k\Tp}}{\sum_{k>m}\bar w_k}
\quad\text{and}\quad
\frac{\sum_{k>m}\bar w_ke^{-2\nu^-_k\Tp}}{\sum_{k>m}\bar w_k}.
\]
\item[(c)] Let $\nu_k=-\log(1-\etap\omega_k)$. If $\bar w_k\propto k^{-\beta}$ with $\beta>1$ and $\nu_k\propto k^\gamma$ on $k>m$, $\sup_{k>m}|\tilde q_k|\to0$ as $m\to\infty$, and $\etap\omega_k(1+|\tilde q_k|)^2\le1-c$ on $k>m$ for some $c>0$, then Thm.~\ref{thm:exchange} and Cor.~\ref{cor:square} hold for every $N\ge1$.
\end{enumerate}
\end{proposition}
Proposition~\ref{prop:multiframe} applies to GD directly on $\theta$; under the hard-initial-condition parameterization, the iteration matrix $I-\etap S^2H_k$ is symmetric only in the $S^{-2}$-weighted inner product, introducing cross-frame terms into part~(a).

\emph{Proof.} \emph{(a)} With $d_k=0$ on $k>m$ and converged label fine-tuning on $\{1,\ldots,m\}$, Thm.~\ref{thm:factor} gives
\[
\R(\Tp,m)=\Delta t\sum_{k>m}\lambda_k\bigl\|(I-\etap H_k)^{\Tp}\tilde g_k\bigr\|^2 .
\]
Expanding $\tilde g_k$ in the orthonormal eigenbasis $\{v_{kj}\}$ of $H_k$ yields
\[
\bigl\|(I-\etap H_k)^{\Tp}\tilde g_k\bigr\|^2=\sum_{j=1}^{N}|b_{kj}|^2(1-\etap\xi_{kj})^{2\Tp}=\sum_{j=1}^{N}|b_{kj}|^2e^{-2\nu_{kj}\Tp},
\]
and dividing by $\R(0,m)$ gives part~(a).

\emph{(b)} Let $Z$ be the lower shift operator $(Zv)_n=v_{n-1}$ with $v_0=0$. Then
\[
\Delta t\,\tilde D_k=I-\tilde q_kZ,
\qquad
H_k=\omega_k\,(I-\tilde q_kZ)^*(I-\tilde q_kZ),
\]
so $\xi_{kj}=\omega_k\,\sigma_j(I-\tilde q_kZ)^2$. Because $\|Z\|\le1$, every unit vector $v$ satisfies $1-|\tilde q_k|\le\|(I-\tilde q_kZ)v\|\le1+|\tilde q_k|$; since $|\tilde q_k|\le1$, squaring preserves both bounds. Monotonicity of $\xi\mapsto-\log(1-\etap\xi)$ on $[0,1/\etap)$ gives $e^{-2\nu^+_k\Tp}\le e^{-2\nu_{kj}\Tp}\le e^{-2\nu^-_k\Tp}$; weighting by $\lambda_k|b_{kj}|^2$ and summing over $j$ (using $\sum_j|b_{kj}|^2=\|\tilde g_k\|^2$) and $k>m$ yields both bounds.

\emph{(c)} On $[0,1-c]$, $u\mapsto-\log(1-u)$ has derivative in $[1,1/c]$; setting $u_k=\etap\omega_k$ and $\delta_k=(1\pm|\tilde q_k|)^2-1$ gives
\[
\Bigl|\frac{\nu^\pm_k}{\nu_k}-1\Bigr|\le\frac{|\delta_k|}{c}\le\frac{3}{c}\,\sup_{k>m}|\tilde q_k|\to0
\]
uniformly on $k>m$, so $\nu^\pm_k=\nu_k(1+o(1))$. Applying the proof of Thm.~\ref{thm:exchange} to both sandwiching sums yields $2\nu_{m+1}t_\varepsilon(m)\to x_\varepsilon$, and Cor.~\ref{cor:square} follows: for implicit Euler, $\tilde q_k=1/(1+Dk^{2p}\Delta t)\to0$ and $\|\tilde g_k\|^2\to N$ on stiff modes, preserving $\beta=2\alpha$ (with nonzero discretization bias controlled by the triangle-inequality bound above, which holds for any $N\ge1$). Under CN, $\tilde q_k\to-1$ on stiff modes, so part~(b)'s lower bound degenerates.\hfill$\square$

\emph{Check on the 160-point grids.} Evaluating the exact multi-frame law on 160-point grids shows that increasing output frames from $N=1$ to $N=20$ preserves the sign of the budget-scaling slope across all three tested settings (diffusion with $\lambda_k\propto k^{-2}$ and $k^{-6}$, and hyper-diffusion with $\lambda_k\propto k^{-2}$), with all 15 thresholds at $N=20$ falling inside the sandwich bounds of Prop.~\ref{prop:multiframe}(b). All finite-grid predictions in Sec.~\ref{sec:exp_exchange} use the full $N$ output frames.

\section{Additional Results}
\label{app:results}
This appendix reports additional results supporting Sec.~\ref{sec:exp_exchange} and Sec.~\ref{sec:exp_floor}. Appendix~\ref{app:exchange} evaluates the exchange law across deep operator models, and Apps.~\ref{app:floor}--\ref{app:jacobian} cover discretization floors, label coverage, and cross-frequency transfer. Experimental protocols and hyperparameters are given in App.~\ref{app:setup}.

\subsection{Additional Exchange Results}
\label{app:exchange}
Section~\ref{sec:exp_exchange} tests the exchange law in the Dense linear reference model and in deep operator models. This appendix reports the measurements behind those tests: random labels in the linear reference model, budget directions across models, coarse labels, and per-mode physics pretraining rates.

\begin{figure}[!p]
\centering
\includegraphics[width=0.96\textwidth]{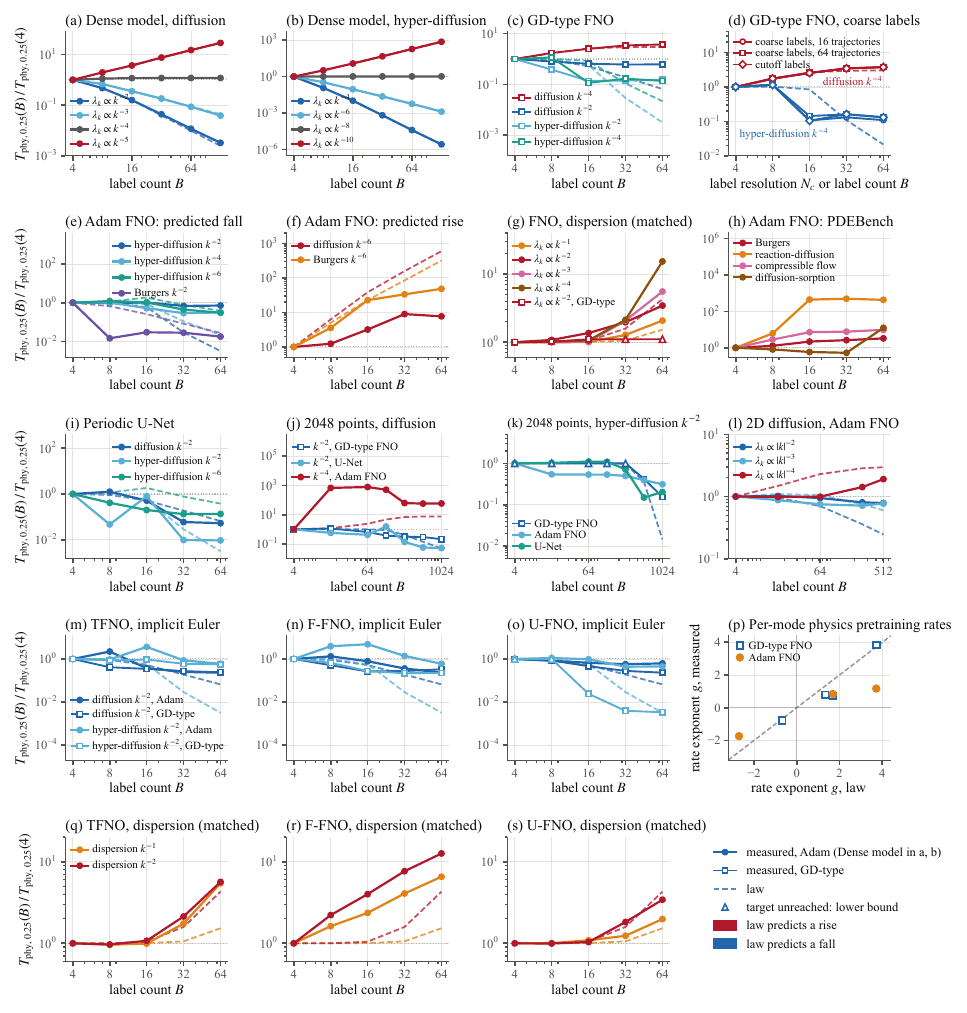}
\caption{Normalized budget curves $\Tpe{0.25}(B)/\Tpe{0.25}(4)$ for the settings that agree with the predicted direction (warm colors: predicted rise; cool colors: predicted fall; gray: predicted flat; solid: measured; dashed: finite-grid law; open triangles: lower bounds). A legend entry $k^{-s}$ denotes the input spectrum $\lambda_k\propto k^{-s}$. (a,b)~Dense linear reference model under random labels. (c--o, q--s)~Deep operator models; panel~(d) varies $N_c$, and panel~(h) shows native PDEBench data, where the law predicts only a rise and makes no prediction for diffusion-sorption. (p)~Measured vs.\ predicted per-mode rate exponents $g$ for the seven fits whose sign agrees (all fits in Table~\ref{tab:modal_rates}).}
\label{fig:exgrid}
\end{figure}

\begin{figure}[!htbp]
\centering
\includegraphics[width=\textwidth]{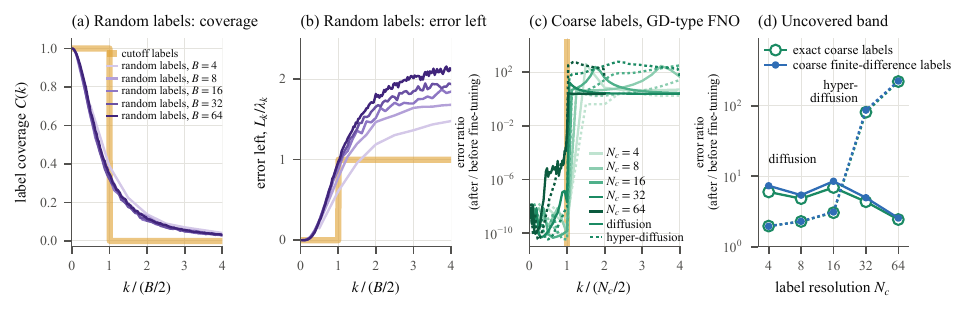}
\caption{Spectral coverage across label protocols. (a,b)~Per-wavenumber coverage $C(k)$ and error left $L_k/\lambda_k$ under random labels in the Dense linear reference model (64 random draws), vs.\ the rescaled wavenumber $k/(B/2)$; gold step: cutoff labels. (c)~Error ratio (after / before fine-tuning) in a GD-type FNO under coarse labels. (d)~The same ratio on the uncovered band ($k>N_c/2$) under labels from the exact solver vs.\ a coarse finite-difference solver (16 labeled trajectories, 3 seeds).}
\label{fig:soft_cutoff}
\end{figure}

\paragraph{Random labels in the Dense linear reference model.}
Theorem~\ref{thm:exchange} assumes a sharp covered band $k\le m$, whereas random labels have no explicit cutoff. We therefore test whether the law still holds under random labels in the Dense linear reference model. There, $B$ random labels span a soft low-frequency band that rolls off near $k=B/2$ (Fig.~\ref{fig:soft_cutoff}a,b), so we compare the fitted exponents of the physics pretraining budget with the cutoff-label predictions. As shown in Fig.~\ref{fig:exgrid}a,b, over $B=16$--$128$ the fitted exponents agree with the predictions within $0.13$ on diffusion ($\alpha=1$--$2.5$) and within $0.03$ on hyper-diffusion ($\alpha=2$--$5$), and the implicit-Euler discretization floor stays below the target throughout. Two caveats apply. At $\Delta t=0.05$, low modes are time-resolved (non-stiff), so exponents at small $B$ can turn positive. The borderline spectrum $\lambda_k\propto k^{-1}$ ($\beta=1$) lies outside the condition $\beta>1$ of Thm.~\ref{thm:exchange}. Thus, in the Dense linear reference model, random labels follow the same budget scaling as cutoff labels with $m=B/2$.

\paragraph{Direction of exchange across deep operator models.}
Section~\ref{sec:exp_exchange} reports budget directions for deep operator models (Fig.~\ref{fig:exchange_main}b, Table~\ref{tab:nonlinear}). Here we state how a direction is counted and which prediction each PDE is compared against. For each setting, we compare $\Tpe{0.25}$ at the smallest and largest label counts $B$ (or label resolutions $N_c$) that reach the target ($\varepsilon=0.25$). A setting agrees with the law when its budget changes by more than $10\%$ in the predicted direction; settings with at most one attained budget, or with crossings below the checkpoint spacing, are excluded from directional counts. The prediction depends on the physics residual. Diffusion (1D and 2D, including the borderline 2D spectrum $\lambda_k\propto |k|^{-2}$) and hyper-diffusion are compared against finite-grid implicit-Euler predictions. Controlled Burgers uses nonlinear implicit-Euler physics pretraining and is compared against the linearized operator. Dispersion and the PDEBench experiments use the matched residual ($|c_k|=1$). Figure~\ref{fig:exgrid} shows the normalized budget curves of the agreeing settings. On dispersion, the Adam FNO budget rises across all four input spectra, and TFNO, F-FNO, and U-FNO rise at both spectra tested (Table~\ref{tab:dispersion}). Thus, every dispersion setting in Table~\ref{tab:dispersion} follows the rise predicted under the matched residual, while fitted exponents and budget ratios differ from the law in magnitude.

\begin{table}[!htbp]
\centering
\small
\begin{tabular}{lcc}
\toprule
Input spectrum & Law & Adam FNO \\
\midrule
$\lambda_k\propto k^{-1}$ & $+0.13$ & $+0.25$ \\
$\lambda_k\propto k^{-2}$ & $+0.49$ & $+0.44$ \\
$\lambda_k\propto k^{-3}$ & $+0.90$ & $+0.60$ \\
$\lambda_k\propto k^{-4}$ & $+1.32$ & $+0.89$ \\
\bottomrule
\end{tabular}
\hspace{24pt}
\begin{tabular}{lcc}
\toprule
Model & $\lambda_k\propto k^{-1}$ & $\lambda_k\propto k^{-2}$ \\
\midrule
Law & $1.53$ & $4.3$ \\
TFNO & $5.43$ & $5.65$ \\
F-FNO & $6.55$ & $12.6$ \\
U-FNO & $1.98$ & $3.42$ \\
\bottomrule
\end{tabular}
\caption{Budget scaling on 1D dispersion with the matched residual and cutoff labels. \emph{Left:} fitted exponents $d\log\Tpe{0.25}/d\log B$. \emph{Right:} budget ratios $\Tpe{0.25}(64)/\Tpe{0.25}(4)$. \emph{Law}: finite-grid prediction.}
\label{tab:dispersion}
\end{table}

\paragraph{Coverage of random and coarse labels.}
The exchange law is stated in terms of label coverage $m$, so we check which wavenumbers random and coarse labels cover (Fig.~\ref{fig:soft_cutoff}). In the Dense linear reference model, random inputs span a subspace concentrated at low wavenumbers. We define the per-wavenumber coverage $C(k)$ as the diagonal of the input-span projector $\Pi_B$, averaged over sine and cosine components, so that $\sum_k C(k)=B/2$. As shown in Fig.~\ref{fig:soft_cutoff}a,b, for $\lambda_k\propto k^{-2}$ the coverage profiles across $B=8$--$64$ collapse within $0.04$ once $k$ is rescaled by $B/2$, while $L_k/\lambda_k$ can slightly exceed one above $B/2$ because of oblique cross-mode projection. Coarse labels, which keep inputs unfiltered and supervise $k\le N_c/2$ (Prop.~\ref{prop:coarse}), instead give a sharp spectral cutoff. In a GD-type FNO with $\lambda_k\propto k^{-4}$, the per-mode error ratio $r_k$ (error after over error before fine-tuning) drops well below one for $k\le N_c/2$ and exceeds one on $k>N_c/2$ (Fig.~\ref{fig:soft_cutoff}c). This matches cutoff labels ($k\le B/2$) in both the uncovered-band median $r_k$ and the budget ratios: increasing $N_c$ from $4$ to $64$ raises the diffusion budget and lowers the hyper-diffusion budget with either $16$ or $64$ labeled trajectories (Fig.~\ref{fig:exgrid}d). Labels from a coarse finite-difference solver change the uncovered band like exact coarse labels (Fig.~\ref{fig:soft_cutoff}d) and give the same budget directions ($3.21\times$ and $0.365\times$). By contrast, in an FNO, $B=4$ random labels already suppress error across nearly all retained modes (median $r_k$ near $10^{-3}$), which leaves the physics pretraining budget nearly flat over $B=4$--$64$. Thus, coarse labels act as cutoff labels with $m=N_c/2$, whereas random labels cover a soft band near $k=B/2$ in the linear reference model and nearly all modes in an FNO.

\begin{figure}[!htbp]
\centering
\includegraphics[width=\textwidth]{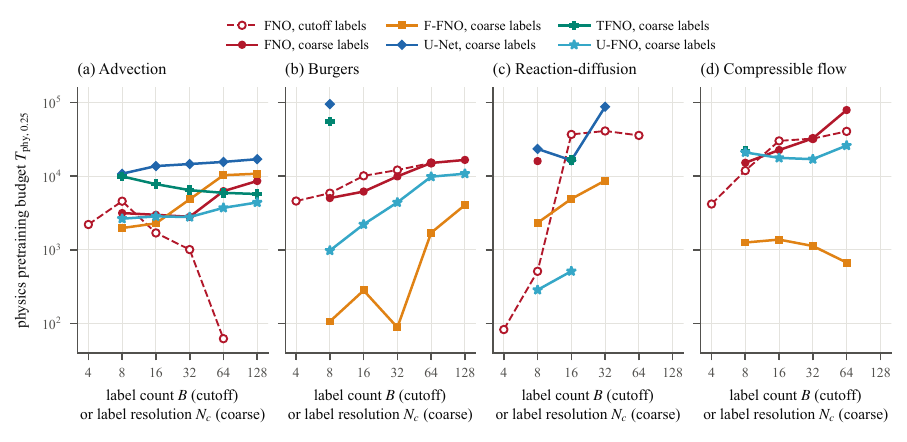}
\caption{Budgets $\Tpe{0.25}$ on native PDEBench data vs.\ cutoff label count $B$ (dashed; FNO only) and label resolution $N_c$ (solid; five models). Only settings that reach the target within $10^5$ steps are shown.}
\label{fig:pdebench}
\end{figure}

\paragraph{Coarse labels across models and benchmarks.}
We next report how often coarse labels follow the predicted budget direction across models and benchmarks. With $64$ labeled trajectories, coarse labels match the predicted direction in $9$ of $10$ controlled settings on Burgers and dispersion (spectrally restricted fine-grid solutions; Table~\ref{tab:coarse_controlled}). On the three PDEBench equations solved from GRFs with $\lambda_k\propto k^{-2}$, budgets rise by more than $10\%$ in $11$ of $15$ settings (Table~\ref{tab:pdebench_eq}): TFNO stays within $10\%$ on advection and reaction-diffusion, and F-FNO and U-Net fall on compressible flow. Measured rises on advection and reaction-diffusion are smaller than the finite-grid predictions of $98$ and $64$, which assume no preconditioning. On native PDEBench trajectories sampled directly on coarse grids, $15$ of $20$ settings rise as predicted, $2$ fall (F-FNO on compressible flow and TFNO on advection), and $3$ do not reach the target (two U-Net settings and TFNO on reaction-diffusion; Table~\ref{tab:nonlinear} and Fig.~\ref{fig:pdebench}). Several entries need qualification. For U-FNO, one of three seeds degrades late in physics pretraining on advection and on Burgers (the remaining two seeds give $1.72$ and $12.2$, respectively), and individual seeds on compressible flow give $0.90$, $0.93$, and $1.23$. The two TFNO lower bounds reach the target only at $N_c=8$, and U-FNO on reaction-diffusion only at $N_c=8$ and $16$ (ratio $1.79$). The exchange law, derived for time-dependent PDEs with GRF inputs, makes no prediction on constant-input diffusion-sorption ($2$ of $5$ models rise) or steady 2D Darcy flow (FNO budget ratio $0.32$). Thus, coarse labels follow the predicted direction in most settings, with the exceptions listed above.

\begin{table}[!htbp]
\centering
\small
\begin{tabular}{llcccccc}
\toprule
 & & \multicolumn{5}{c}{Physics pretraining budget $\Tpe{0.25}$ at $N_c$} & \\
\cmidrule(lr){3-7}
Problem & Model & 4 & 8 & 16 & 32 & 64 & Ratio \\
\midrule
Burgers ($\lambda_k\propto k^{-2}$) & FNO & $80$ & $442$ & $544$ & $210$ & $26$ & $0.32$ \\
(Law: $0.027$) & F-FNO & $115$ & $93$ & $587$ & $1280$ & $2170$ & \disagree{$19$} \\
 & U-Net & $1970$ & $2870$ & $158$ & $103$ & $78$ & $0.040$ \\
 & TFNO & $1390$ & $762$ & $740$ & $521$ & $194$ & $0.14$ \\
 & U-FNO & $91$ & $626$ & $582$ & $338$ & $57$ & $0.63$ \\
\midrule
Dispersion ($\lambda_k\propto k^{-2}$) & FNO & $369$ & $450$ & $644$ & $1380$ & $5050$ & $13.7$ \\
(Law: $4.3$) & F-FNO & $1880$ & $3130$ & $3620$ & $5790$ & $13800$ & $7.3$ \\
 & U-Net & $3.6\times10^4$ & $3.5\times10^4$ & $5.8\times10^4$ & -- & -- & $\ge2.8$ \\
 & TFNO & $2710$ & $4380$ & $7230$ & $12000$ & $19500$ & $7.2$ \\
 & U-FNO & $1030$ & $1220$ & $1570$ & $2960$ & $14800$ & $14.3$ \\
\bottomrule
\end{tabular}
\caption{Budgets $\Tpe{0.25}$ under coarse labels on controlled Burgers and dispersion (Adam, 3 seeds). \emph{Ratio}: budget at $N_c=64$ over that at $N_c=4$. \text{--}: target not reached within $10^5$ steps; $\ge$: lower bound; \disagree{gray}: disagrees with the predicted direction (opposite change or within $10\%$).}
\label{tab:coarse_controlled}
\end{table}

\begin{table}[!htbp]
\centering
\small
\begin{tabular}{llcccccc}
\toprule
 & & \multicolumn{5}{c}{Physics pretraining budget $\Tpe{0.25}$ at $N_c$} & \\
\cmidrule(lr){3-7}
Problem & Model & 4 & 8 & 16 & 32 & 64 & Ratio \\
\midrule
Advection & FNO & $678$ & $4.6$ & $341$ & $1300$ & $1990$ & $2.9$ \\
(Law: $98$) & F-FNO & $5160$ & $9020$ & $7230$ & $7280$ & $8950$ & $1.7$ \\
 & U-Net & $5.0\times10^4$ & $9.8\times10^4$ & $9.7\times10^4$ & -- & -- & $\ge2.0$ \\
 & TFNO & $4790$ & $2980$ & $1630$ & $4760$ & $5110$ & \disagree{$1.07$} \\
 & U-FNO & $995$ & $53$ & $276$ & $4910$ & $9650$ & $9.7$ \\
 & FNO, cutoff & $4930$ & $7980$ & $7020$ & $3510$ & $7580$ & $1.54$ \\
\midrule
Reaction-diffusion & FNO & $76$ & $86$ & $86$ & $95$ & $111$ & $1.45$ \\
(Law: $64$) & F-FNO & $111$ & $101$ & $96$ & $85$ & $244$ & $2.2$ \\
 & U-Net & $1780$ & $2650$ & $4.7\times10^4$ & $2.4\times10^4$ & $2050$ & $1.15$ \\
 & TFNO & $130$ & $109$ & $104$ & $122$ & $121$ & \disagree{$0.93$} \\
 & U-FNO & $63$ & $89$ & $107$ & $102$ & $129$ & $2.06$ \\
 & FNO, cutoff & $5.9\times10^4$ & $7.3\times10^4$ & $8.7\times10^4$ & $9.6\times10^4$ & -- & $\ge1.7$ \\
\midrule
Compressible flow & FNO & $210$ & $282$ & $398$ & $467$ & $402$ & $1.9$ \\
(Law: $\uparrow$) & F-FNO & $342$ & $400$ & $318$ & $222$ & $258$ & \disagree{$0.76$} \\
 & U-Net & $1060$ & $872$ & $598$ & $341$ & $618$ & \disagree{$0.58$} \\
 & TFNO & $1210$ & $786$ & $933$ & $1200$ & $1340$ & $1.11$ \\
 & U-FNO & $270$ & $476$ & $953$ & $1350$ & $1310$ & $4.85$ \\
 & FNO, cutoff & $133$ & $131$ & $191$ & $504$ & $361$ & $2.7$ \\
\bottomrule
\end{tabular}
\caption{Budgets $\Tpe{0.25}$ under coarse labels and cutoff labels (rows marked \emph{cutoff}, with $B$ in place of $N_c$) on three PDEBench equations solved from GRF inputs (Adam, 3 seeds; columns and symbols as in Table~\ref{tab:coarse_controlled}). On compressible flow, one U-FNO seed diverges at the final checkpoint after all $\Tpe{0.25}$ crossings are recorded (the other two seeds give $4.64$).}
\label{tab:pdebench_eq}
\end{table}

\paragraph{Label fine-tuning duration and frequency coupling.}
The exchange law assumes that label fine-tuning leaves uncovered modes unchanged (Cor.~\ref{cor:division}). We test how the measured budget direction depends on this assumption by extending label fine-tuning of the GD-type FNO from $10^4$ to $3\times10^4$ steps. When all layers are updated, the longer fine-tuning amplifies uncovered-band error at $B=64$: by $12\times$ on diffusion and $1500\times$ on hyper-diffusion relative to the physics-pretrained checkpoint, in one seed. The diffusion budget still rises with $B$ in all three seeds, but on hyper-diffusion two seeds give opposite directions and the third does not reach the target. When updates are restricted to spectral weights, the error ratio on uncovered modes stays within $4\times10^{-6}$ of one, and both fine-tuning durations yield identical physics pretraining budgets, which rise on diffusion (ratios $3.65$--$6.02$) and fall on hyper-diffusion ($0.012$--$0.015$) in every seed. Thus, the predicted direction is stable when label fine-tuning keeps modes decoupled, whereas long all-layer fine-tuning can break it through cross-frequency coupling (App.~\ref{app:channels}).

\paragraph{Per-mode physics pretraining rates.}
The exchange law attributes the budget trend to the per-mode decay rate $\nu_k\propto k^\gamma$ of physics pretraining (Thm.~\ref{thm:exchange}), so we measure this rate directly. For each wavenumber $k$, let $t_k$ be the first physics pretraining step at which the error energy at $k$ falls below $0.25$ of its persistence value (log-interpolated across checkpoints; Adam checkpoints are spaced by $3\times$). We fit the empirical rate exponent $g=-d\log t_k/d\log k$ over $k=3$--$33$ and compare it with the finite-grid prediction (Table~\ref{tab:modal_rates}). All four attained GD-type fits match the predicted sign. Under Adam on diffusion with $\lambda_k\propto k^{-2}$ and $k^{-4}$, per-mode rates are nearly flat ($g=0.02$ and $0.10$); these are the settings where Adam's budget departs from the finite-grid predictions, which assume no preconditioning. Nonetheless, the direction of change in Adam's own $t_k$ from $k=3$ to $33$ matches its budget trend from $B=4$ to $64$ in five of six settings. Thus, the budget trend follows the measured per-mode rates in most settings, and Adam's departures from the law coincide with flattened rates.

\begin{table}[!htbp]
\centering
\small
\begin{tabular}{llccc}
\toprule
Problem & Input spectrum & Law & GD-type FNO & Adam FNO \\
\midrule
Diffusion & $\lambda_k\propto k^{-2}$ & $+1.33$ & $+0.79$ & $+0.02$ \\
 & $\lambda_k\propto k^{-4}$ & $-0.68$ & $-0.78$ & $+0.10$ \\
 & $\lambda_k\propto k^{-6}$ & $-2.70$ & -- & $-1.74$ \\
Hyper-diffusion & $\lambda_k\propto k^{-2}$ & $+3.72$ & $+3.84$ & $+1.17$ \\
 & $\lambda_k\propto k^{-4}$ & $+1.69$ & $+0.73$ & $+0.84$ \\
 & $\lambda_k\propto k^{-6}$ & $-0.33$ & -- & $+0.58$ \\
\bottomrule
\end{tabular}
\caption{Fitted per-mode rate exponents $g$ on the 160-point grid (implicit Euler, 3 seeds); $g>0$ means faster decay at higher $k$. \emph{Law}: finite-grid prediction; \text{--}: no fit, because fewer than ten modes reach the $0.25$ level within $3\times10^5$ steps.}
\label{tab:modal_rates}
\end{table}

\subsection{Discretization Floors}
\label{app:floor}
This appendix gives the details behind the floor predictions of Sec.~\ref{sec:exp_floor}: the settings in Fig.~\ref{fig:mech}a, the comparison across model variants, and the spectral location of the floor.

\paragraph{Predicted and measured discretization floors.}
Theorem~\ref{thm:factor} predicts that physics-only error converges to the discretization floor, which depends on the numerical scheme and not on the model. Figure~\ref{fig:mech}a tests this by comparing physics-only FNO test error (5 seeds) with the floor computed before training under CN, implicit Euler, and Pad\'e(2,2), including refined time steps. Error lies within $12\%$ of the analytical floor across 1D linear settings and within $2\%$ on 2D diffusion. On controlled Burgers, where the floor is solved by Newton's method, error lies within $5\%$ of the floor under CN and within $16\%$ under implicit Euler. The $22$ points comprise $20$ settings and replicate runs of diffusion with $\lambda_k\propto k^{-2}$ and $k^{-3}$. Settings whose analytical floor lies below optimization precision (CN at $\Delta t/4$; Pad\'e(1,2)) reach $4.5$--$16\times10^{-6}$ and are not drawn. Under the exact one-step map on Burgers, where the floor vanishes, error reaches $1.74\times10^{-5}$ (3 seeds, $3\times10^4$ steps). Under the matched residual, error instead reaches $1.0\times10^{-6}$, $3.0\times10^{-7}$, and $4.9\times10^{-7}$ on diffusion ($\lambda_k\propto k^{-2}$ and $k^{-3}$) and hyper-diffusion. Across eight model variants on hyper-diffusion, physics-only error reaches $1.00$--$1.08\times$ the CN floor (Table~\ref{tab:arch}). Thus, physics-only error tracks the computed floor across schemes, time steps, and model variants, and drops to optimization precision when the floor vanishes.

\begin{table}[!htbp]
\centering
\small
\resizebox{\textwidth}{!}{%
\begin{tabular}{lcccc}
\toprule
 & & \multicolumn{3}{c}{Error ratio (after / before fine-tuning)} \\
\cmidrule(lr){3-5}
 & Physics-only & Random labels, & Cutoff labels, & Band-limited labels \\
Model & error / floor & $B=2$ & $B=128$ & ($k=49$--$80$), $B=2$ \\
\midrule
FNO with 64 / 48 / 32 modes & 1.01 / 1.01 / 1.08 & 0.24 / 0.14 / 0.86 & 0.11 / 0.008 / 0.016 & 3.7 / 2.5 / 1.8 \\
Linear FNO, spectral-only / all-layer updates & 1.00 & $3\times10^{-4}$ / $2\times10^{-5}$ & 0.62 / 0.43 & 0.061 / 0.99 \\
Linear TFNO of rank 16 / 4, spectral-only updates & 1.00 & 0.0015 / 0.0086 & 0.65 / 0.67 & $1.5\times10^3$ / 311 \\
Periodic U-Net & 1.002 & 0.0032 & -- & 0.115 \\
Periodic CNN & 1.03 & 0.0031 & 0.20 & 1.3 \\
\bottomrule
\end{tabular}}
\caption{Architecture comparison on 1D hyper-diffusion under CN ($\lambda_k\propto k^{-2}$, floor $6.72\times10^{-4}$, 5 seeds). Entries separated by `/' follow the order of the variants in the first column; \text{--}: not run. In every model, $88$--$94\%$ of physics-only error lies above $k=48$.}
\label{tab:arch}
\end{table}

\paragraph{Spectral location of the discretization floor.}
The wavenumber band that carries the floor determines which labels can remove it (Sec.~\ref{sec:exp_floor}), so we check the predicted location across schemes and time steps. On hyper-diffusion, the share of the floor above $k=48$ drops from $94\%$ under CN to $1.6\%$ under implicit Euler, which concentrates error at $k=17$--$48$ (Fig.~\ref{fig:mech}b). Pad\'e(2,2) also concentrates the floor at high wavenumbers, whereas the L-stable Pad\'e(1,2) floor lies below optimization precision. Halving the CN time step $\Delta t$ lowers physics-only error by $8\times$ on hyper-diffusion and $16\times$ on diffusion, matching the analytical floors, and raises the diffusion floor share above $k=64$ from $41\%$ to $66\%$. On Burgers, measured error shares lie within $1.2$ percentage points of the predicted floor shares ($86.5\%$ vs.\ $86.9\%$ at $k>32$ under CN; $87.7\%$ vs.\ $86.5\%$ at $k\le16$ under implicit Euler). Thus, the scheme and time step set where the floor sits, and measured error spectra follow the predicted location on linear PDEs and on Burgers.

\subsection{Label Coverage}
\label{app:labels}

This appendix details floor removal by label fine-tuning (Sec.~\ref{sec:exp_floor}). Throughout, the \emph{error ratio} is test NMSE after label fine-tuning divided by test NMSE at the physics-pretrained checkpoint (App.~\ref{app:metrics}).

\begin{figure}[!htbp]
\centering
\includegraphics[width=\textwidth]{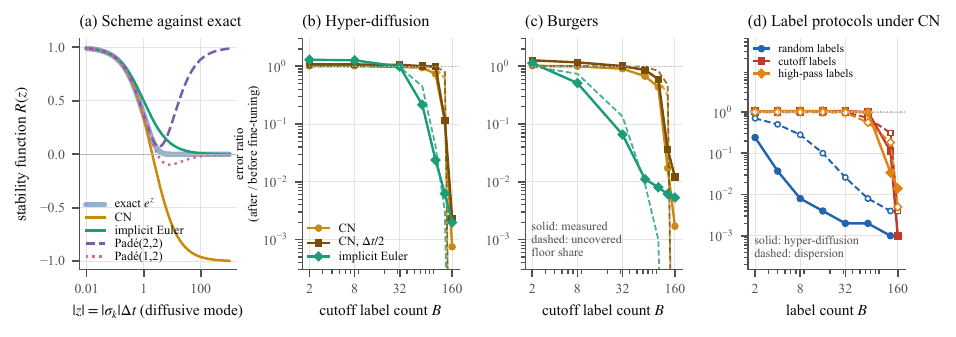}
\caption{Numerical schemes, discretization floors, and label coverage. (a)~Stability function $R(z)$ of each scheme vs.\ the exact $e^{z}$ ($z=\sigma_k\Delta t\le0$). (b,c)~Error ratio (after / before fine-tuning) in FNO (solid) vs.\ the predicted uncovered floor share (dashed) across cutoff label count $B$, on hyper-diffusion and Burgers. (d)~The same ratio under random, cutoff, and high-pass labels with CN on hyper-diffusion (solid) and dispersion (dashed). Panels (b--d) use 5 seeds.}
\label{fig:movefloor}
\end{figure}

\paragraph{Random, cutoff, and high-pass labels.}
We first vary the label protocol under a fixed physics residual. Random labels excite all modes, so they cover the floor band at any $B$. On diffusion with $\lambda_k\propto k^{-2}$ and a CN residual, label fine-tuning on $B=2$ random labels leaves $0.09$ of the pretrained error and $B=8$ leaves $0.007$ (Table~\ref{tab:label_random}); on Burgers at $B=2$, CN at $\Delta t/2$ and the exact one-step map leave $0.15$ and $0.34$. Cutoff and high-pass labels cover only part of the spectrum, and their error reduction tracks the fraction of the discretization floor inside the covered band (Fig.~\ref{fig:movefloor}b--d). Thus, the error removed by label fine-tuning follows the share of the floor that the labels cover.

\begin{table}[!htbp]
\centering
\small
\begin{tabular}{llcccc}
\toprule
 & & \multicolumn{4}{c}{Error ratio (after / before fine-tuning) at $B$} \\
\cmidrule(lr){3-6}
Problem & Physics residual & $2$ & $8$ & $32$ & $64$ \\
\midrule
Diffusion ($\lambda_k\propto k^{-2}$) & CN & $0.093$ & $0.0071$ & $0.0015$ & $0.0010$ \\
Diffusion ($\lambda_k\propto k^{-3}$) & CN & $0.012$ & $0.0037$ & $0.0015$ & $0.0012$ \\
Burgers ($\nu=0.02$) & CN & $0.14$ & $0.021$ & $0.0050$ & $0.0031$ \\
Burgers ($\nu=0.02$) & Implicit Euler & $0.085$ & $0.029$ & $0.0091$ & $0.0061$ \\
Burgers ($\nu=0.05$) & CN & $0.044$ & $0.0048$ & $0.0013$ & $0.00081$ \\
\bottomrule
\end{tabular}
\caption{Error ratios in FNO under random labels (geometric means over 5 seeds).}
\label{tab:label_random}
\end{table}

\paragraph{Fixed label coverage across physics residuals.}
Section~\ref{sec:exp_floor} fixes the labels and changes the scheme. Here we give the numbers behind Fig.~\ref{fig:mech}c and extend the comparison to Pad\'e schemes. On hyper-diffusion, $B=64$ cutoff labels cover $k\le32$. Label fine-tuning on these labels leaves CN error essentially unchanged, yet cuts implicit-Euler error to $0.17$ of its pretrained value ($0.22$ in a replicate run). Under Pad\'e(2,2), $91\%$ of the discretization floor lies above $k=48$, so the error ratio stays near one ($0.95$--$1.10$) through $B=96$. On diffusion at $B=96$, Pad\'e(2,2), CN, and Pad\'e(1,2) leave $0.77$, $0.52$, and $0.18$. Thus, across schemes, the uncovered floor share accounts for the ordering of the error ratios, and cross-frequency coupling further reduces uncovered error at large $B$.

\subsection{Cross-Frequency Transfer}
\label{app:channels}
Corollary~\ref{cor:division} assumes decoupled modes, whereas deep operator models couple frequencies through shared layers and nonlinearities. This appendix measures that coupling during label fine-tuning and tests whether the pretrained Jacobian predicts it (Prop.~\ref{prop:transfer}).

\paragraph{Decoupled and coupled label fine-tuning.}
We first compare label fine-tuning with decoupled and with coupled modes on 1D hyper-diffusion under CN. In a linear FNO whose label fine-tuning updates only spectral weights, modes stay decoupled ($\mathcal K_{UC}=0$ in Eq.~\eqref{eq:transfer}): $B=128$ cutoff labels ($k\le64$) leave $61.7\%$ of pretrained error, matching the $62.0\%$ floor share on $k>64$. In the FNO of Sec.~\ref{sec:exp_setup} (hereafter \emph{standard FNO}), shared layers and activations couple frequencies ($\mathcal K_{UC}\neq0$). The same $B=128$ cutoff labels cut error to $11\%$ through beneficial transfer into $k>64$, whereas $B=2$ band-limited labels on $k=49$--$80$ raise total error to $3.7\times$ its pretrained value by amplifying low modes (Table~\ref{tab:arch}). Thus, shared layers and nonlinearities break strict mode decoupling and can either reduce or amplify uncovered error. The next two paragraphs isolate the two coupling channels and test predictions from the pretrained Jacobian.

\paragraph{Channel ablation.}
To identify which component couples frequencies during label fine-tuning, we separately remove nonlinear activations and freeze shared spatial parameters (Table~\ref{tab:coupling}). With both channels disabled (spectral-only linear FNO), error on every uncovered mode is preserved exactly ($1.00$). Enabling either channel alone can strongly perturb uncovered modes: at $B=2$ cutoff labels, shared parameters alone amplify uncovered-band error $121\times$ on diffusion with $\lambda_k\propto k^{-2}$, while nonlinearities alone amplify it $292\times$ for $\lambda_k\propto k^{-3}$. Across 180 FNO runs on linear PDEs, label fine-tuning raises total test error in 87 runs; in all 87 cases, at least $80\%$ of the error increase occurs on uncovered modes. Thus, both shared parameters and nonlinear activations transfer error to the uncovered band, and error increases after label fine-tuning arise mainly there.

\begin{table}[!htbp]
\centering
\small
\begin{tabular}{lcccc}
\toprule
 & \multicolumn{2}{c}{\shortstack{Uncovered error ratio (after / before\\fine-tuning), $B=2$ / $8$ / $64$}} & \multicolumn{2}{c}{First-step transfer gain, $B=2$} \\
\cmidrule(lr){2-3}\cmidrule(lr){4-5}
Coupling channels enabled & $\lambda_k\propto k^{-2}$ & $\lambda_k\propto k^{-3}$ & $\lambda_k\propto k^{-2}$ & $\lambda_k\propto k^{-3}$ \\
\midrule
None (spectral-only linear FNO) & 1 / 1 / 1 & 1 / 1 / 1 & $3\times10^{-9}$ & $10^{-11}$ \\
Shared parameters only & 121 / 79 / 10 & 13.7 / 21.8 / 3.3 & 94 & 0.41 \\
Nonlinear activations only & 8.5 / 2.8 / 1.6 & 292 / 71 / 11 & 1.2 & 0.10 \\
Both (standard FNO) & 411 / 140 / 7.5 & 162 / 43 / 1.3 & 141 & 1.3 \\
\bottomrule
\end{tabular}
\caption{Ablation of cross-frequency coupling channels in FNO during label fine-tuning (1D diffusion, cutoff labels, 3 seeds). The first-step transfer gain is $\|\Delta e_U\|^2/\|\Delta e_C\|^2$ for one small GD step on the label loss at the physics-pretrained checkpoint (Prop.~\ref{prop:transfer}).}
\label{tab:coupling}
\end{table}

\begin{figure}[!htbp]
\centering
\includegraphics[width=0.86\textwidth]{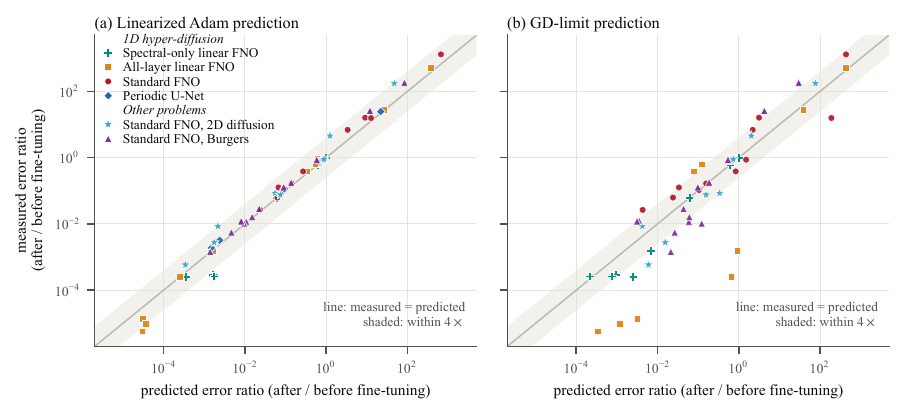}
\caption{Measured error ratios (after / before fine-tuning) vs.\ predictions from the physics-pretrained Jacobian under (a)~linearized Adam and (b)~the GD limit of Eq.~\eqref{eq:transfer}. Each point is one model, label protocol, and band; the line marks equality and shading marks agreement within $4\times$ (bands and seeds in App.~\ref{app:jacobian_procedure}).}
\label{fig:jacobian}
\end{figure}

\paragraph{Prediction from the physics-pretrained Jacobian.}
\label{app:jacobian}
Finally, we test whether this transfer can be predicted before label fine-tuning. We evaluate the linearized tangent-kernel model around the physics-pretrained checkpoint and compare its predicted error ratio with the measured one (Fig.~\ref{fig:jacobian}; App.~\ref{app:jacobian_procedure}). On 1D hyper-diffusion, $B=128$ cutoff labels ($k\le64$) leave $0.617$ of total error in the spectral-only linear FNO, matching the linearized Adam prediction of $0.617$, and leave $0.105$ in the standard FNO vs.\ $0.088$ predicted. Conversely, $B=2$ band-limited labels on $k=49$--$80$ amplify low-band ($k\le32$) error $506\times$ in the all-layer linear FNO and $1310\times$ in the standard FNO, vs.\ $379\times$ and $664\times$ predicted. Linearization also captures the direction of low-band amplification on 2D diffusion and nonlinear Burgers, with larger deviations in magnitude. Across all $67$ recorded entries, linearized Adam lies within $4\times$ of the measured ratio in $63$; the four exceptions ($5.2$--$6.8\times$) all have measured ratios below $3\times10^{-4}$, where error is removed in both cases. The GD limit of Eq.~\eqref{eq:transfer} departs by more than $4\times$ in $22$ of $60$ entries. Thus, linearized Adam around the pretrained checkpoint predicts the error ratio within $4\times$ in most entries and is more accurate than the GD limit.

\section{Experimental Details}
\label{app:setup}
This appendix gives the details behind Sec.~\ref{sec:exp_setup} in the same order: benchmarks (App.~\ref{app:benchmarks}), models and training (App.~\ref{app:training}), physics residuals and solver labels (App.~\ref{app:methods}), and metrics (App.~\ref{app:metrics}). Appendix~\ref{app:controls_setting} lists the settings of the theory controls. Throughout, we compare two-stage training against physics-only and label-only training from identical initializations. Unless noted otherwise, all methods are evaluated on unfiltered test inputs $a\sim\mu$, which retain all Fourier modes.

\subsection{Benchmarks and Reference Solutions}
\label{app:benchmarks}
Table~\ref{tab:benchmarks} summarizes the benchmark PDEs, spatial grids, output frames $N$, and input distributions (GRFs with power spectra $\lambda_k\propto k^{-1}$ to $k^{-6}$, or supplied dataset initial states). The controlled benchmarks comprise four APEBench problems (1D diffusion, 1D dispersion, 1D hyper-diffusion, and 2D diffusion), the nonlinear 1D Burgers equation, and three PDEBench equations (advection, reaction-diffusion, and compressible flow) solved under the same controlled protocol with $\lambda_k\propto k^{-2}$ ($\alpha=1$). The native benchmarks are five PDEBench datasets: advection, Burgers, reaction-diffusion, compressible flow, and diffusion-sorption; diffusion-sorption results are reported in App.~\ref{app:exchange}.

\begin{table}[!htbp]
\centering
\small
\resizebox{\textwidth}{!}{%
\begin{tabular}{lllll}
\toprule
Problem & Parameters & Grid & Output frames $N$ & Inputs \\
\midrule
Diffusion (1D) & \multirow{3}{*}{difficulty scenarios} & \multirow{3}{*}{160; 2048 for large $B$} & \multirow{3}{*}{20} & \multirow{3}{*}{GRF, $\lambda_k\propto k^{-1}$--$k^{-6}$} \\
Dispersion (1D) & & & & \\
Hyper-diffusion (1D) & & & & \\
Diffusion (2D) & difficulty scenario & $64\times64$ & 20 & GRF, $\lambda_k\propto |k|^{-2}$--$|k|^{-4}$ \\
Burgers (controlled) & $\nu=0.02$ or $0.05$ & 160 & 20 ($\Delta t=0.01$) & GRF, $\lambda_k\propto k^{-2}$ or $k^{-6}$, $\max|a|=1$ \\
\midrule
Advection & $\beta=1$ & 256 & 40 & dataset initial states \\
Burgers & $\nu=0.01/\pi$ & 256 & 40 & dataset initial states \\
Reaction-diffusion & $\nu=0.5$, $\rho=1$ & 256 & 20 & dataset initial states \\
Compressible flow & Rand, periodic, $\eta=\zeta=10^{-8}$ & 128 & 10 & dataset initial states \\
Diffusion-sorption & PDEBench coefficients & 256 & 20 & random fields$^{*}$ \\
\bottomrule
\end{tabular}}
\caption{Benchmark problems (top: controlled; bottom: PDEBench). PDEBench grids subsample every fourth point (every eighth for compressible flow) of the 1024-point source files. $^{*}$Because native PDEBench diffusion-sorption uses constant initial states, its controlled variant uses inputs $\sigma(1.5f/\mathrm{std}\,f)$ where $f$ is a Fourier series over $k=1$--$32$ with amplitude $k^{-1}$.}
\label{tab:benchmarks}
\end{table}

On the 160-point APEBench hyper-diffusion grid, normalized difficulty $-64$ places the stiff onset at $k=16$. Controlled 1D Burgers solves $u_t+(u^2/2)_x=\nu u_{xx}$ on $[0,1)$ ($\nu=0.02$ by default) on the 160-point grid. Its reference trajectories use double-precision integrating-factor RK4 with 400 substeps per frame and two-thirds dealiasing; they retain $0.44$ and $0.65$ of the initial energy at the final output frame under $\lambda_k\propto k^{-2}$ and $k^{-6}$. The discrete scheme solution $u_h$, which defines the discretization floor, is solved separately by Newton's method with the exact scheme Jacobian. For the three PDEBench equations solved from GRF inputs with $\lambda_k\propto k^{-2}$, we scale each GRF sample $g$ to $\max|g|=1$ and set $a=g$ for advection (256-point grid, $N=40$, exact shift), $a=0.5+0.4g$ for reaction-diffusion (256-point grid, $N=20$, Strang splitting), and $(\rho,v,p)=(1+0.2g_1,\,0.5g_2,\,1+0.2g_3)$ for compressible flow (128-point grid, $N=10$, MUSCL with Rusanov flux). Their solver labels are generated with the propagator of the matched residual.

PDEBench exchange experiments use 512 test inputs, a pool of 64 labeled trajectories, and 6000 unlabeled inputs. Under cutoff labels, band-limited inputs are re-solved with the matched-residual propagator. Under native coarse labels, solver labels subsample the 64 unfiltered PDEBench trajectories at $N_c$ equally spaced spatial points ($N_c=8$--$128$ on the 256-point grid, and $N_c=8$--$64$ on the 128-point compressible-flow grid).

\subsection{Models and Training}
\label{app:architectures}
\label{app:training}
\paragraph{Architectures.}
Table~\ref{tab:architectures} lists the models on the 160-point 1D benchmarks. On the 2048-point grid, FNO retains 512 modes; in 2D, it uses width 32 and 32 modes per axis. The linear FNO removes nonlinear activations and retains all 81 grid modes; its \emph{spectral-only} variant updates only per-mode spectral weights during label fine-tuning and freezes the lifting, pointwise, and projection layers. TFNO factorizes spectral weights as $W_{iok}=\sum_rA_{ir}B_{or}C_{kr}$, and each U-Fourier layer augments spectral convolution with a two-level circular U-Net path. Architecture ablations also include FNOs with 32 or 48 modes, CP-factorized TFNOs of rank 4 or 16, and a 4-layer periodic CNN (circular convolutions of kernel width 9 and channel width 48). Every deep operator model enforces $u_{\theta,0}(a)=a$ via $u_{\theta,n}(a)=a+t_n G_{\theta,n}(a)$, where $G_\theta$ denotes the backbone network.

\paragraph{Training.}
Table~\ref{tab:training} gives the two-stage training schedules. Adam physics pretraining draws 64 fresh unlabeled inputs per step, and label fine-tuning starts from a fresh optimizer state. The GD-type FNO changes both the architecture (linear FNO) and the physics pretraining optimizer (momentum SGD), so it does not isolate the optimizer alone. Main APEBench experiments average over five seeds unless stated otherwise: seeds 10--14 for discretization-floor and label-coverage experiments and 15--19 for exchange experiments. All experiments run on NVIDIA RTX PRO 6000 GPUs.

\begin{table}[!htbp]
\centering
\small
\begin{tabular}{ll}
\toprule
Model & Configuration \\
\midrule
Dense linear reference model & $160\times160$ matrix per output frame \\
FNO & 4 Fourier layers, width 48, 64 modes \\
Linear FNO & no activations, 81 modes \\
TFNO & CP-factorized FNO, rank 4 or 16 \\
F-FNO$^{\ast}$ & 4 residual blocks: spectral convolution and 2-layer MLP \\
U-FNO$^{\ast}$ & 3 Fourier and 3 U-Fourier layers \\
Periodic U-Net & 3 levels of circular convolutions, widths 32/64/128 \\
\bottomrule
\end{tabular}
\caption{Models on the 160-point 1D benchmarks (2048-point and 2D settings in text). $^{\ast}$One-dimensional reductions of the published architectures, not the authors' original code.}
\label{tab:architectures}
\end{table}

\begin{table}[!htbp]
\centering
\small
\resizebox{\textwidth}{!}{%
\begin{tabular}{llll}
\toprule
Stage & Optimizer & Learning rate & Steps \\
\midrule
Physics pretraining, Adam & Adam & $10^{-3}$ & $10^5$ \\
Physics pretraining, GD-type & Momentum SGD (momentum 0.9) & $3\times10^{-3}$ & $3\times10^5$ (160-point grid); $10^5$ (2048-point grid) \\
Label fine-tuning & Adam, cosine decay & $10^{-4}$ & 3000; $10^4$ in exchange experiments \\
\bottomrule
\end{tabular}}
\caption{Default training schedules for the two stages.}
\label{tab:training}
\end{table}

\subsection{Physics Residuals and Label Protocols}
\label{app:methods}
\paragraph{Physics residuals.}
On APEBench, the CN physics residual is $r^{\mathrm{CN}}_{h,n}=(u_{n+1}-u_n)/\Delta t-\mathcal A(u_{n+1}+u_n)/2$, where $\mathcal A$ is applied spectrally with $\sigma_k=\log(m_k)/\Delta t$ from APEBench's exact one-step multiplier $m_k$ at wavenumber $k$. Implicit Euler, Pad\'e(2,2), and Pad\'e(1,2) substitute their respective stability functions. Refining the residual time step to $\Delta t/r$ for $r\in\{1,2,4\}$ produces $rN$ output frames over the same horizon $\tau$. The \emph{matched residual} $(\hat u_{k,n+1}-q_k\hat u_{k,n})/\Delta t$ applies the exact one-step propagator, which is analytic in Fourier space on linear PDEs and numerically integrated on nonlinear PDEs (hence not solver-free). It vanishes on reference trajectories ($d_k=0$, $|c_k|=1$) and serves both as a zero-floor control in discretization-floor tests and as the physics residual on dispersion and PDEBench.

\paragraph{Random, cutoff, and band-limited labels.}
Random labels draw unfiltered inputs $a_i\sim\mu$, which retain all Fourier modes. Frequency-filtered protocols instead zero out the Fourier modes of $a_i$ outside a target band before solving. Grouping real Fourier modes into sine--cosine pairs, \emph{cutoff labels} with even label count $B$ retain coordinates $1,\dots,B$, i.e., $k\le B/2$, and \emph{high-pass labels} retain coordinates $9,\dots,8+B$, i.e., $k=5,\dots,4+B/2$; \emph{band-limited labels} retain a fixed wavenumber interval (or radial shell in 2D) at any $B$. Filtered inputs are solved accurately and supervised across all $N$ output frames.

\paragraph{Coarse labels.}
Coarse labels keep inputs unfiltered and restrict the spatial label resolution to $N_c$. On controlled benchmarks, the label fine-tuning loss retains modes $k\le N_c/2$ of the trajectory error, i.e., the band-restricted loss of Prop.~\ref{prop:coarse} with $m=N_c/2$. For a linear PDE, whose Fourier modes evolve independently, the retained part of the reference trajectory is the solution of a spectral solver that carries only the modes $k\le N_c/2$. On native PDEBench data, the label fine-tuning loss evaluates pointwise error at $N_c$ equispaced grid points, following Adam physics pretraining on the matched residual (Table~\ref{tab:training}, 3 seeds). This pointwise loss aliases modes above $N_c/2$ onto the retained band, so it can also constrain those modes and is not covered by Prop.~\ref{prop:coarse}. On these data we use $m=N_c/2$ as the nominal coverage and test only the predicted direction.

\subsection{Metrics and Physics Pretraining Budgets}
\label{app:metrics}
\label{app:exchange_protocol}
\paragraph{Error metrics.}
Test NMSE is $\sum_i\|u_\theta(a_i)-u_{\mathrm{ref}}(a_i)\|_h^2/\sum_i\|u_{\mathrm{ref}}(a_i)\|_h^2$ over the discrete space--time grid. Interior Fourier modes are weighted by two so that per-wavenumber energies sum to NMSE, and band-restricted ratios restrict both numerator and denominator to the same band. PDEBench experiments follow standard practice and report final-epoch relative $L^2$ error across output frames $n=1,\ldots,N$. The \emph{error ratio} divides test error after label fine-tuning by test error at the same physics-pretrained checkpoint before label fine-tuning.

\paragraph{Measuring the physics pretraining budget.}
To measure the physics pretraining budget at each label count $B$ (or label resolution $N_c$), we run label fine-tuning from every saved physics pretraining checkpoint with identical solver labels and schedule. Let $\overline{\R}(\Tp,B)$ be the across-seed geometric mean of test errors after label fine-tuning from checkpoint $\Tp$; we aggregate before interpolation so that single seeds that do not reach the target are retained. Then $\Tpe{\varepsilon}(B)$ is the log-interpolated first crossing of
\[
  \overline{\R}(\Tp,B)\le\varepsilon\,\overline{\R}(0,B),
\]
where $\overline{\R}(0,B)$ is the label-only error at the same $B$. Empirical budget-scaling exponents fit $s_\varepsilon=d\log\Tpe{\varepsilon}/d\log B$.

\paragraph{Finite-grid predictions.}
Finite-grid predictions evaluate the two-stage risk of Thm.~\ref{thm:factor} directly on each model's spatial and temporal grid, using the numerical scheme's physics residual, the empirical GRF input spectrum, coefficient GD from persistence, and converged label fine-tuning on the covered band; the predicted budget then follows from Eq.~\eqref{eq:budget}. The linear reference model counts stable coefficient-GD steps, whereas deep operator models count optimizer steps under adaptive preconditioning and the $t_n^2$ frame weighting from $u_{\theta,n}(a)=a+t_n G_{\theta,n}(a)$ (App.~\ref{app:theory}). We therefore compare normalized budget curves $\Tpe{0.25}(B)/\Tpe{0.25}(4)$ and scaling directions, not raw step counts. On the 160-point diffusion grid, physics-only Adam FNOs reach $1.24\times$ the implicit-Euler discretization floor under $\lambda_k\propto k^{-2}$, and $4.3\times10^{-6}$ and $2.5\times10^{-7}$ under $\lambda_k\propto k^{-4}$ and $k^{-6}$, whose analytical floors lie below optimization precision.

\subsection{Theory Controls and Jacobian Prediction}
\label{app:controls_setting}
Table~\ref{tab:control_settings} lists configurations for the exact exchange-law verification (Fig.~\ref{fig:exchange_main}a), random-label experiments in the Dense linear reference model (Fig.~\ref{fig:exgrid}a,b), and the exact risk-factorization check (Thm.~\ref{thm:factor}).

\begin{table}[!htbp]
\centering
\footnotesize
\setlength{\tabcolsep}{4pt}
\begin{tabular}{@{}l p{0.25\textwidth} p{0.27\textwidth} p{0.27\textwidth}@{}}
\toprule
Setting & Exact law (Fig.~\ref{fig:exchange_main}a) & Random labels (Fig.~\ref{fig:exgrid}a,b) & Factorization (Thm.~\ref{thm:factor}) \\
\midrule
Model & Dense, $N=1$ & Dense, $N=1$, real-linear & Diag, Dense, and intermediate subspace, $N=8$ \\
Equation & diffusion, zero-floor residual with implicit-Euler weights, $D\Delta t=\Delta t=1$ & diffusion and hyper-diffusion, implicit Euler, $\Delta t=1$ & diffusion, implicit Euler, $D=1$, $\Delta t=0.05$ \\
Modes & $K=2^{22}$ & 128 wavenumbers (256 real coordinates) & $K=24$ \\
Input spectrum & $\lambda_k=k^{-2\alpha}$ & $\lambda_k=k^{-2\alpha}$ & $\lambda_k=k^{-2}$ \\
Solver labels & cutoff labels $k\le m$, converged label fine-tuning & random labels from $\mu$, 32 draws, converged label fine-tuning & random labels, $B=6$, finite label fine-tuning \\
Physics pretraining & GD from persistence, $\etap=0.5/\max_k\omega_k$ & GD from persistence, $\etap=1/\max_k\omega_k$ & plain GD \\
Threshold & $\varepsilon=0.25$, bisection in $\log t$ & $\varepsilon=0.25$, log-interpolated over 6000 checkpoints & $\Tp\in\{0,10,100,1000\}$, $\Tl\in\{0,1,10,100,5000\}$ \\
\bottomrule
\end{tabular}
\caption{Configurations of the three theory controls in the linear reference model.}
\label{tab:control_settings}
\end{table}

\paragraph{Exact exchange law.}
The exact-law experiment in Sec.~\ref{sec:exp_exchange} uses a zero-floor residual with implicit-Euler weights ($d_k=0$, $|c_k|=1+k^2$ at $D\Delta t=\Delta t=1$), giving $w_k=\lambda_k(1-e^{-k^2})^2\propto k^{-2\alpha}$ ($\beta=2\alpha$) and $\omega_k=\lambda_k(1+k^2)^2\propto k^{4-2\alpha}$ ($\gamma=4-2\alpha$) on $k>m$ up to $(1+k^{-2})^2\le1.082$, and $\le1.025$ for $k\ge9$. Using $\nu_k=-\log(1-\etap\omega_k)$, we solve $\sum_{k>m}w_ke^{-2\nu_kt}=\varepsilon\sum_{k>m}w_k$ for continuous $t_\varepsilon$ via log-space bisection to relative tolerance $10^{-12}$, and solve $F_{\beta,\gamma}(x_\varepsilon)=\varepsilon$ via trapezoidal integration on $s\in[1,10^8]$ ($2\times10^5$ log-spaced nodes). The rescaled risk ratio converges toward $F_{\beta,\gamma}$ in Eq.~\eqref{eq:scaling}, with maximum deviation dropping from $0.026$ at $m=8$ to $0.0017$ at $m=128$. For random labels (Fig.~\ref{fig:exgrid}a,b), $L_k(B,\infty)=\E[(I-\Pi_B)\Lambda(I-\Pi_B)]_{kk}$ is averaged over 32 draws on diffusion ($u_t=u_{xx}$) and hyper-diffusion ($u_t=-u_{xxxx}$) at $\Delta t=1$, where all modes are stiff.

\paragraph{Risk factorization.}
\label{app:controls_factor}
Across all 68 checkpoints with numerically nonzero risk, direct automatic-differentiation GD on $\mathcal L_{\mathrm{phy}}$ and $\mathcal L_{\mathrm{label}}$ matches the closed-form product $\sum_k P_k(\Tp)L_k(B,\Tl)$ (Thm.~\ref{thm:factor}) to floating-point precision (relative error at most $6\times10^{-13}$ at every checkpoint) across Diag ($U_k=e_k$), Dense ($U_k=I$), and an intermediate subspace model ($U_k$ spanning $e_k$ plus three random orthogonal directions). We repeat the check for the band-restricted loss of Prop.~\ref{prop:coarse}, evaluated on a 32-point grid from the discrete Fourier transform of the prediction error (12 wavenumbers, $m=4$, $B=6$ unfiltered inputs). GD matches Eq.~\eqref{eq:coarse_factor} to relative error at most $4\times10^{-13}$ at all 40 checkpoints in Diag and Dense. At convergence, the Diag risk equals the risk under cutoff labels on $k\le4$, whereas the Dense risk is $4.3\times$ larger at $B=6$ and equals it at $B=48$.

\paragraph{Jacobian prediction.}
\label{app:jacobian_procedure}
At each physics-pretrained checkpoint $\theta_0$, we freeze the Jacobian $J_{\theta_0}$ and run label fine-tuning on the linearized model $u_{\theta_0}+J_{\theta_0}\delta\theta$ using the same solver labels and 3000-step cosine-decayed Adam schedule (learning rate $10^{-4}$), alongside 400 CGLS iterations approximating the minimum-norm GD limit in Eq.~\eqref{eq:transfer}. Both evaluations use exact Jacobian--vector and vector--Jacobian products on the full test set (Fig.~\ref{fig:jacobian}): Eq.~\eqref{eq:transfer} is exact for plain GD on the linearized model, whereas linearized Adam provides the practical approximation for nonlinear FNOs. In Fig.~\ref{fig:jacobian}, label protocols are random, cutoff, or band-limited, and bands are all modes, low, or high: $k\le32$ and $k=65$--$80$ on 1D hyper-diffusion (5 seeds; periodic U-Net under linearized Adam only), $|k|\le16$ and $|k|\ge24$ on 2D diffusion, and $k\le32$ and $k=49$--$80$ on Burgers (3 seeds each).

\end{document}